# Experimental design and scoring shape model rankings across biological AI benchmarks

Tian Cai[1,†], Gangxuan Zhou[2,†], Zhong-Qi Fan[1], Alfred Wei Chieh Kow[3], Guo-Yue Lv[1,*]

[1]China-Singapore Belt and Road Joint Laboratory on Liver Disease Research, First Hospital of Jilin University, Changchun, Jilin, China. [2]School of Mathematical Sciences, Beijing Normal University, Beijing, China. [3]Division of Hepatobiliary & Pancreatic Surgery, Department of Surgery, National University Hospital, Singapore.

[†]These authors contributed equally. [*]Corresponding author. E-mail: lvgy@jlu.edu.cn

## Abstract

Leaderboards guide the choice of AI models in biology, yet the reliability of their rankings has not been examined across the field. We treat biological benchmarks as experimental designs, whose tasks are few, related and different in kind, and analyze 16 configurations of six benchmarks spanning protein fitness and structure, single-cell analysis, genomics, pathology and drug discovery, with about 530 entrants and 840 tasks. No single best model could be identified in 12 of the 16 configurations, and rankings were less reliable for new kinds of task than for new experiments of the kinds already included. To compare sources of uncertainty in one unit, we rebuilt each leaderboard under alternative samples of experiments and scoring choices. Experimental design and scoring protocol reordered the leading models by similar amounts, and together changed a median of 16% of leading pairs. These changes fell mainly on differences that the benchmark had not resolved: resolved pairs were reversed in 4% of rebuilds on average, against 32% for unresolved pairs, and the new leader came from the original confidence set in a median of 99% of rebuilds. The same analysis shows which experiments are worth adding: in ProteinGym, assigning 50 new proteins to the least represented function types is projected to narrow the resolution by 27%, against 10% if present proportions are kept. Leaderboards should report sets of candidate best models and resolved differences, not only a single ranked list.

Foundation models for proteins, genomes, cells, tissues and molecules are compared mainly on public leaderboards. ProteinGym ranks nearly one hundred protein fitness predictors on 217 deep mutational scanning (DMS) assays[1,2]; the Critical Assessment of Structure Prediction (CASP) has ranked structure predictors in blind rounds for three decades[3,4]; and Open Problems[5], the Nucleotide Transformer benchmark[6], HEST[7] and the Therapeutics Data Commons (TDC)[8] serve single-cell analysis, DNA language models, pathology and drug discovery. Ranks on these leaderboards are cited as evidence of state-of-the-art performance[9,10] and guide which model is taken into the laboratory. The reliability of these rankings has not been examined across biology.

Criticism of benchmarks is extensive but scattered. Rankings are sensitive to seeds, task selection and aggregation[11–14]; comparisons between leading language models are often fragile[15,16]; rankings of biomedical challenges change with the test cases and the ranking scheme[17–19]; and for single biological benchmarks, performance and rankings vary with protein, metric and data split[1,2,20]. Most of these studies examine one source of uncertainty on one benchmark, each with its own measure, so the sources cannot be compared in size. For language models, benchmarks themselves are now assessed by checklists of design practices[21], by reliability coefficients from generalizability theory[22–25] and by frameworks that score each benchmark on a few complementary metrics[26]. No comparable assessment exists for the benchmarks of biological AI.

Such an assessment has to start from the fact that a biological benchmark is an experimental design. Its tasks are experiments, so a benchmark holds tens to hundreds of them, not thousands, and each new one costs laboratory work. The experiments are nested and related: assays share a protein or a study, evaluation domains share a structure target, and metrics share a dataset, the pseudo-replication familiar from experimental biology[27,28]. They fall into different kinds of task: stability, binding and catalytic activity are different mechanisms, and a model suited to one need not suit another. And the reference values are measurements with their own noise. Ranking models on such a benchmark is an inference from a small, structured sample of experiments, and improving the benchmark means deciding which experiments to add.

In this Analysis, we examine 16 configurations of 15 public score matrices from six benchmarks in five areas of biology, with about 530 entrants and 840 tasks, and ask three questions (Fig. 1a). First, how well does a leaderboard separate its leading models? Second, how well does a ranking generalize: to further experiments of the kinds that a benchmark contains, and to other kinds of task? Third, how much does the order of the leading models depend on the experimental design of a benchmark, that is, the experiments sampled and the kinds of task they cover, and how much on its scoring protocol: measurement noise, metric, aggregation rule and set of entrants (Table 1)? We find that no single best model could be identified in 12 configurations; that rankings were less reliable for other kinds of task than for further experiments of the kinds included; and that design and scoring protocol reordered the leading models by similar amounts, mostly among unresolved pairs, with the new leader nearly always from the original confidence set. We implemented the estimators in a Python package, benchmetry.

## Results

### Sixteen leaderboards as experimental designs

A leaderboard is a matrix of scores for models on tasks. We describe a score by additive effects of the task, the model and three levels of interaction, plus measurement noise (Methods):

$$x_{mt} = \mu_t + a_m + b_{m,k(t)} + c_{m,u(t)} + d_{mt} + e_{mt}. \tag{1}$$

Here $a_m$ is the consistent difference between models that a rank is meant to report; $b$ is the interaction of a model with the kind of task $k(t)$; $c$ is its interaction with the resampling unit $u(t)$, the protein or structure target that several tasks share; $d$ is the interaction with the single task; and $e$ is noise of known variance from training runs or finite test sets. The model was fitted by restricted maximum likelihood[29].

Which terms count as error depends on how a rank is read (Fig. 1b). Read for the tasks as given, only noise is error. Read for other experiments of the kinds included, unit and task interaction are error as well[30]. Read for kinds of task that the benchmark lacks, kind interaction is added. Each reading has its own reliability $G$, the share of the variance of a model’s aggregate score that reflects consistent differences between models[22,23] (Extended Data Fig. 1).

A rank also depends on six choices that a reader of a leaderboard does not see, two in the experimental design and four in the scoring protocol, each with a recognized flaw as its consequence (Table 1). They can be assessed from the published scores and their annotations; flaws that need other data, among them leakage between training and test data[31,32], errors in reference values, weak baselines[33,34] and unequal tuning effort[11], are outside this analysis (Extended Data Table 1).

We assembled 15 score matrices: ProteinGym zero-shot and supervised; four CASP rounds (CASP14 to CASP17[35,36]); six Open Problems tasks; the Nucleotide Transformer benchmark; HEST; and TDC ADMET (absorption, distribution, metabolism, excretion and toxicity), the last under two rules for entrants with missing tasks, giving 16 configurations (Fig. 1c; Supplementary Tables 1 and 2). Their tasks have a recorded design: ProteinGym’s 217 assays cover 186 proteins from 124 studies in five function types, and the 23–154 evaluation units of a CASP round belong to 23–77 structure targets. Interaction accounted for 15% to 92% of the score variance other than the task effect, with a median of 50%, and exceeded the model effect in 8 of 16 configurations.

## Most leaderboards do not resolve their leading models

Treating tasks as a sample, we estimated for every pair among the ten leading models the resolution: the difference that a two-sided test at the 5% level would just declare non-zero when the benchmark’s units are resampled. A 95% confidence set for the best model[37] contained a single model in four configurations and 2–50 models in the other twelve (Fig. 2a and Extended Data Table 2). The reliability $G$ of the top-ten order when units are resampled ranged from 0.00 (CASP17) to 0.99, with a median of 0.89 (Fig. 2b). Of the 144 gaps between adjacent leading models, 22 exceeded the resolution of their pair (13 after Holm’s correction), against 326 of the 576 gaps between leaders that are not adjacent, and six configurations resolved no adjacent gap. In CASP14, AlphaFold2[10] led by 14 standard errors; in the three later rounds no adjacent gap was resolved, and the confidence sets held 14 of 79, 25 of 40 and 50 of 57 groups. A gap of the observed median size between adjacent leaders would reach the resolution only with a median of 31 times the present number of units (Fig. 2a).

On ProteinGym’s official score, the lead was 0.00004 in mean Spearman correlation against a resolution of 0.010, in line with the standard errors that ProteinGym publishes ($r = 0.994$ with ours across 96 models; Supplementary Note 11).

Tasks that share a unit carry less information than their number suggests. We express this as a design effect[38], the error variance of the aggregate relative to that of the same number of unrelated tasks. With proteins or structure targets as units, the effective number of tasks was 77–83% of the nominal number for ProteinGym, CASP14 and CASP15 and 47% for CASP16, whose 154 evaluation units belong to 58 targets. In four Open Problems tasks every item is one metric on one of three to six datasets. With datasets as units, the 24 items of label projection carried the information of about five and its resolution widened 2.5-fold; without these four tasks, 17 of 108 adjacent gaps were resolved and 8 of 12 configurations had several candidates for the best model (Supplementary Note 9). The study is a further level. Sixty-four of ProteinGym’s 66 stability assays come from one study[39]. With assays weighted equally, a model-by-study component (likelihood-ratio test, $P = 2 \times 10^{-7}$), estimated across all function types, reduced the 217 assays to an effective 42 for zero-shot models and 28 for supervised models. Resampling cannot confirm this size, because for stability it has one study to draw. With that study as one unit, $G$ fell from 0.90 to 0.50 (95% interval 0.16–0.91) when units were drawn without regard to function type, mostly because the share of stability assays then varies; with the five function types as fixed strata it was 0.93 (0.59–0.95), against 0.91 with proteins as units, and 0.89 (0.60–0.93) against 0.88 under ProteinGym’s official score (Fig. 2c; Supplementary Note 13.7). With proteins resampled, two of the five changes of leader on ProteinGym’s official leaderboard were not resolved (Fig. 2d).

## A reliable ranking need not transfer to other kinds of task

Model-by-task interaction followed the kind of task. In ProteinGym, a second axis of variation separates structure-aware from alignment-based models (Fig. 3a), and model types have partly opposite strengths: inverse-folding models scored 0.17 Fisher-$z$ units above expectation on stability assays and 0.10 below on activity assays (Fig. 3b). Assay annotations predicted 17% of this interaction for held-out assays but 1% for held-out studies (Fig. 3c): because nearly all stability assays come from one study, function type and study of origin cannot be separated there.

Nine configurations record kinds of task. We held out one kind at a time and compared the ranking on it with the ranking on the remaining tasks, with random held-out sets of the same size as reference. Kendall’s $\tau$ between the two rankings of all models was below its reference for 9 of the 43 kinds after adjustment for multiple comparisons: three function types of zero-shot and two of supervised ProteinGym, two datasets of label projection, and one kind each in dimensionality reduction and the Nucleotide Transformer benchmark; none stood out in TDC, batch integration or denoising (Fig. 3d). With organismal fitness or stability assays held out from zero-shot ProteinGym, $\tau$ was 0.57, against 0.88 for random sets (Supplementary Note 15.2). Across versions, the ranking of all 96 models on the 132 assays added in ProteinGym version 1.0 agreed less with that on the 85 earlier assays ($\tau = 0.76$) than in 98% of random splits of the proteins, but not without the stability assays; among the ten earlier leaders, 13 of 45 pairs were reversed (7 expected; $P = 0.06$), all involving one model family (Fig. 3e; Supplementary Note 14).

The variance components separate the three readings of a rank (Fig. 4a). With the tasks as given, noise could be estimated in three benchmarks, where it was 1–5% of the variance of reported scores, with interaction 13–45 times larger (Extended Data Fig. 2a), and the order of the ten leading models was highly reproducible (reliability of at least 0.98); on single tasks, the leader was stable on about half of the TDC and Nucleotide Transformer tasks (Extended Data Fig. 3). For other experiments of the kinds included, the reliability was 0.92 (95% interval 0.86–0.96) for ProteinGym, 0.97 for the Nucleotide Transformer benchmark and 0.94 and 0.90 for the two TDC configurations; Fig. 2b resamples units without regard to kind, so its values also reflect the mix of kinds (0.63 for the Nucleotide Transformer benchmark). For other kinds of task it was lower and much less certain. Because the ten leaders are selected on the scores that are analyzed, its estimate is biased downward (0.13 for ProteinGym); adjusted for the selection by simulation, it was 0.56 (0.22–0.81) for ProteinGym, 0.24 (0.00–0.70) for the Nucleotide Transformer benchmark and 0.70 (0.38–0.89) for label projection, against 1.00 for other units there; for TDC the two readings agreed (Supplementary Note 18). Error bars from training runs or seeds therefore describe the first and smallest of three uncertainties.

## How much each choice moves a ranking

Under the 19 alternative metrics that seven leaderboards publish, the leader changed in 7 cases, all in zero-shot ProteinGym, CASP15 and CASP17 (Extended Data Table 3). In CASP15 and CASP17 the leader also changed between our reconstructions of CASP’s two official rules. The set of entrants matters too: in TDC ADMET, MapLight + GNN was first in 99.8% of task resamples among the 14 models that cover all 22 tasks and in 55% once a model that lacks one task, minimol, was admitted (Extended Data Fig. 2c,d).

To compare all the choices in one unit, we rebuilt each leaderboard 1,000 times for every subset of the choices it allows, in the manner of a multiverse analysis[40]. A perturbed choice always differed from the published one: units and kinds were resampled, noise was redrawn, the metric was replaced by another published metric and the aggregation rule by one of two other rules, and a fifth of the entrants was removed. In the four Open Problems tasks above, datasets counted as design and the set of metrics as protocol. For each rebuild we recorded the share of the 45 pairs among the ten leading models whose order differed from the reference order, and attributed the share under joint perturbation to the choices by Shapley values[41,42].

Under joint perturbation, 5% (ProteinGym supervised) to 53% (CASP17) of leading pairs changed order, with a median of 16% (Fig. 5a). Design and protocol moved the order by similar amounts: perturbing the design alone changed a median of 11% of leading pairs and perturbing the protocol alone 12%, and each changed more pairs in eight configurations (Supplementary Table 12). By Shapley values the design accounted for a median of 44% of the changes (range 5–85%). The comparison depends on what counts as an alternative: when the published metric or rule could be drawn again, the design was ahead in ten configurations, and in twelve when the items of the four Open Problems tasks were also resampled as units (Supplementary Note 17).

## What a rebuilt leaderboard keeps

What the rebuilds changed was mostly what the leaderboard had not resolved. The published leader was first in a median of 58% of joint rebuilds. Yet the leader of a rebuild belonged to the published 95% confidence set for the best model in a median of 99% of rebuilds, and in at least 90% in 14 configurations; in the 11 configurations whose set held at most a quarter of the entrants, the median was 95% (Fig. 5b). Pairs behaved alike: the 348 pairs among the ten leaders that their benchmark resolved were reversed in 4% of joint rebuilds on average and the 372 unresolved pairs in 32%, so that 89% of all reversals fell on unresolved pairs; the frequency fell from 46% for gaps below a quarter of their resolution to 0.2% for gaps above four times (Fig. 5c). The same held when only the protocol was perturbed (2% against 26%), although the resolution is estimated under the published protocol, and when one half of a benchmark’s units was used to resolve pairs and the other half to test them (3% against 34% in 13 configurations; Supplementary Note 19).

The exceptions mark where a scoring choice changes the question. In zero-shot ProteinGym the leader of a rebuild lay outside the published confidence set in 46% of rebuilds, because another model leads under the two metrics that score the identification of the best variants; such metrics measure a different objective, which has to be stated before models are compared. Of the resolved pairs, 22 were reversed in more than a tenth of the rebuilds of the protocol alone: nine in zero-shot ProteinGym, and 13 elsewhere whose gaps were at most 1.3 times their resolution. Otherwise a confidence set and the resolved differences held under other samples of experiments and other scoring choices; a first place and an exact order did not.

## Which experiments would improve a benchmark

For other experiments of the kinds included, the limit is the number of independent units: doubling the proteins, targets or tasks would narrow the median resolution of adjacent pairs by 30–39% in every configuration, whereas removing all measurement noise would narrow it by 3–8% where noise could be estimated (Extended Data Figs. 4 and 5d; Supplementary Note 16). Across kinds, the limit is the number of kinds: on ProteinGym, the Nucleotide Transformer benchmark and label projection, kind interaction, which few kinds cannot average out, made up 91–100% of the error, and further units of the same kinds do not remove it.

Within a benchmark, experiments differ greatly in value. ProteinGym’s official score weights its five function types equally, so the 12 proteins with binding assays carried 57% of the error variance of comparisons between leading models and the 66 proteins with stability assays 6% (Fig. 4b). By the fitted components, one further binding protein would reduce this variance 48 times as much as one further stability protein, and 50 new proteins allocated to minimize it (37 binding, 10 expression and 3 activity) would narrow the resolution by 28%. Giving each new protein to the function type with the fewest, a rule that needs no model, would achieve 27%, against 10% for the present proportions and 1% if all were stability assays (Supplementary Table 13). These projections extend the binding proteins about fourfold and ignore the cost of an assay. A model-free check agreed in direction and roughly in size: deleting six binding proteins widened the bootstrap standard error of leading-pair differences by 16% (predicted, 25%), six expression proteins by 3% (3%) and six proteins of any other type by about 1% or less (Fig. 4c).

The same diagnostics indicate how far a benchmark can be reduced[43,44]. Ten ProteinGym assays ranked later models well (Kendall’s $\tau$ 0.83) but underpredicted the models that outscored every calibration model, so a claim of a new best model calls for the full benchmark (Supplementary Figs. 1–6 and Supplementary Notes 5–8 and 10).

# Discussion

In twelve of 16 configurations, no single best model could be identified, and a leaderboard rebuilt with other admissible choices kept its leader in a median of 58% of cases, although its new leader nearly always came from the original confidence set. What these benchmarks identify is a set of candidate best models and, for the tasks they contain, most of the order. They also register progress: the best ProteinGym model has improved in every assay stratum since 2024 (Extended Data Fig. 6).

These limits follow from the structure of biological benchmarks. Experiments are few, share proteins, targets or studies and differ in kind, a dependence and a cost per item that weigh less where test items are numerous and treated as interchangeable[16,24,43]. This structure, not the noise of training runs, sets what a ranking can support: ProteinGym’s 217 equally weighted assays carried the information of about 42.

A single ranked list conceals this: it names a winner where the data support a set of candidates, and gives no sign of how the order would change with other experiments, metrics or rules. Three results here go beyond reports on single benchmarks[2,17,19,20]. First, expressed in one unit, the sampling of experiments and the scoring protocol moved the order of the leading models by similar amounts, and what they moved was largely what the benchmark had not resolved: confidence sets and resolved differences held under other scoring choices, except where a metric measures a different objective. Second, reliability for further experiments of the kinds included says little about other kinds of task, for which it was lower and, with so few kinds per benchmark, difficult to estimate precisely. Third, the variance components show where the error of a comparison arises, and so which experiments are worth adding.

Treating tasks as a sample is a model, because benchmark tasks are chosen deliberately; the 16 configurations are not independent; and the ten leaders are selected on the same scores, for which only the reliability for other kinds is adjusted. Variance components for kinds rest on three to six kinds, which the model treats as exchangeable, and in ProteinGym function type is confounded with study of origin. The comparison of design and protocol depends on what counts as an alternative choice and on the choices that each benchmark records, and rebuilds reuse the published experiments, so they describe sensitivity and not agreement with new data.

Publishing scores per task and per run, with the unit, study and kind of each task, makes a benchmark auditable. Reporting the resolution, rank intervals and the set of candidate best models states what a leaderboard supports, and the order under the other published metrics and rules shows how far it depends on the protocol (Extended Data Table 4). Reporting by kind is preferable to a single rank where kind interaction dominates. New experiments are best directed to the kinds and units that carry the error.

Benchmarks that are evaluated as carefully as the models they rank, and extended where the evidence is thinnest, would let the field say with known confidence when a new model is better.

# Methods

## Variance-component model

A leaderboard is an $m \times t$ matrix of scores. Task $t$ belongs to a resampling unit $u(t)$ (the protein for ProteinGym, the structure target for CASP, the task itself elsewhere) and, where recorded, to a kind $k(t)$: ProteinGym’s five function types, four classes of genomic element in the Nucleotide Transformer benchmark, the five property classes of TDC ADMET and the datasets of four Open Problems tasks. The model is equation (1), with independent effects of variances $\sigma^2_M$, $\sigma^2_K$, $\sigma^2_U$ and $\sigma^2_T$ and noise of known variance $v_t$ (below; zero where a benchmark gives none, in which case $\sigma^2_T$ includes noise). A facet enters only if it groups tasks into more than one and fewer than $t$ levels. Centering the rows across models removes $\mu_t$; the $m - 1$ orthogonal contrasts of the rows are then independent with covariance

$$\Sigma = \sigma_{\mathrm{M}}^2 J + \sigma_{\mathrm{K}}^2 Z_{\mathrm{K}} Z_{\mathrm{K}}' + \sigma_{\mathrm{U}}^2 Z_{\mathrm{U}} Z_{\mathrm{U}}' + \sigma_{\mathrm{T}}^2 I + \mathrm{diag}(v), \tag{2}$$

where $Z_{\mathrm{K}}$ and $Z_{\mathrm{U}}$ are the indicator matrices of kinds and units and $J$ is the matrix of ones. The restricted log-likelihood is

$$\ell = -\frac{m - 1}{2}\left[\log |\Sigma| + \mathrm{tr}\left(\Sigma^{-1} S\right)\right], \tag{3}$$

up to a constant, with $S$ the sample covariance of the centered rows[29]. We maximized it by Fisher scoring with step halving and non-negativity bounds; standard errors are from the expected information, and a facet was tested by a likelihood-ratio test against a 50:50 mixture of $\chi^2_0$ and $\chi^2_1$. On 80 leaderboards simulated with the ProteinGym design (10 or 40 models), mean estimates were within 4% of the true components and the mean standard errors matched the empirical standard deviations (Supplementary Note 17). Unless stated otherwise, the model was fitted to the ten models with the highest mean score. For ProteinGym, a model-by-study facet (first author and year; 124 studies) was added as a sensitivity analysis.

## Three readings of a rank

For an aggregate with task weights $w$ (summing to 1; equal weights unless stated), the variance of a model’s aggregate is

$$\sigma_{\mathrm{M}}^2 + \sigma_{\mathrm{K}}^2 q_{\mathrm{K}} + \sigma_{\mathrm{U}}^2 q_{\mathrm{U}} + \sigma_{\mathrm{T}}^2 q_{\mathrm{T}} + q_{\mathrm{N}}, \tag{4}$$

with

$$q_{\mathrm{K}} = \left\|Z_{\mathrm{K}}' w\right\|^2, \quad q_{\mathrm{U}} = \left\|Z_{\mathrm{U}}' w\right\|^2, \quad q_{\mathrm{T}} = \left\|w\right\|^2, \quad q_{\mathrm{N}} = \sum_t w_t^2 v_t. \tag{5}$$

The error is $q_{\mathrm{N}}$ for the tasks as given; $q_{\mathrm{N}} + \sigma^2_{\mathrm{U}} q_{\mathrm{U}} + \sigma^2_{\mathrm{T}} q_{\mathrm{T}}$ for other units of the kinds included; and that plus $\sigma^2_{\mathrm{K}} q_{\mathrm{K}}$ for other kinds. The reliability $G$ of each reading is one minus the error over the total. Intervals are 2.5th and 97.5th percentiles of 300 parametric-bootstrap leaderboards drawn from the fitted model with the same design. Without a kind facet, the second reading equals the design-based reliability of the next sections (largest difference 0.07 over the seven such configurations; 0.01 excluding CASP16).

The ten leaders are selected on the scores to which the model is fitted. Selection compresses the variance of their means and biases $\sigma^2_{\mathrm{M}}$, and with it $G$, downward; the bias matters when the error of a reading is large relative to the differences between the leaders. The reliability for other kinds was therefore adjusted by simulation. For each of the nine leaderboards with kinds, pools of as many models as the leaderboard has entrants were simulated with the leaderboard’s design and noise variances and with the interaction components of its ten leaders. The consistent differences were normal or the observed means of the entrants, rescaled so that the mean true reliability of the ten models then selected took 13 values from 0 to 0.98 (1,000 pools each), and the model was fitted to the ten selected models of each pool. The adjusted estimate is the true value at which half of these estimates lay at or below the observed one, and the 95% interval holds the true values for which the observed estimate lay between the 2.5th and 97.5th percentiles of the simulated ones. We report the estimate for the observed shape of the pool with the envelope of the intervals for the two shapes (Supplementary Note 18). For other units the estimate was left unadjusted: in the scenarios closest to the adjusted values, its simulated bias was at most 0.02 for the five configurations quoted in the text and at most 0.04 for the others, except dimensionality reduction (−0.14), where the reliability for other units is itself low.

## Design effect and effective number of tasks

The design effect is the error of the second reading divided by $(\sigma^2_U + \sigma^2_T + \text{mean } v)/t$, the error that $t$ unrelated tasks would give[38]; the effective number of tasks is $t$ divided by it. With a study facet, its variance is added to both terms.

## Rank multiverse and attribution

The reference order of a leaderboard is that of the primary analysis of this paper: the mean over tasks of the primary metric on the analysis scale (for TDC, the mean $z$-score among the entrants present). For ProteinGym and CASP, whose official scores use other aggregation rules, and for TDC, which publishes no aggregate, it is not the order shown on the leaderboard; the official rules are analyzed in Fig. 2a,d, Extended Data Fig. 5 and Supplementary Note 15. A rebuilt leaderboard perturbs a subset of six choices, two of the experimental design and four of the scoring protocol, and a perturbed choice always differs from the published one. Units (U): units are drawn with replacement within each kind (the whole leaderboard is one stratum where no kinds are recorded), and a draw that returns the published sample is repeated. The relatedness of tasks enters through the unit, which keeps the tasks of one protein or target together, and is reported separately as the design effect. Kinds (K): kinds are drawn with replacement; with U, units are drawn within each drawn kind. Noise (N): independent normal noise with the cell’s noise variance is added (primary metric only); because the scores that are resampled already contain noise, N is a stress test and not a replication of the measurements. Metric (M): one of the other published metrics is drawn uniformly, on the models and tasks of the primary matrix. Rule (A): of the mean score, the mean rank (tied scores sharing their average rank) and the mean $z$-score within tasks, one of the two that the reference order does not use is drawn uniformly. Entrants (E): each entrant is kept with probability 0.8, at least one being removed, and ranks and $z$-scores are recomputed among those kept. In four Open Problems tasks (batch integration, denoising, dimensionality reduction and label projection) every item is a metric computed on one of three to six datasets, so that drawing items would change the weights of the metrics. There the datasets are the design (K: datasets drawn with replacement, each with all its items), no further unit is resampled, and the set of metrics belongs to the protocol (M: metrics drawn with replacement, the same draw in every dataset). For every subset $S$ of the choices a leaderboard allows we drew 1,000 rebuilds, with the same random stream for a choice in every subset, and recorded the mean share $d(S)$ of pairs among the ten reference leaders present whose order differed from the reference, and how often the reference leader, if present, was first among all entrants. The Shapley value of a choice is its marginal contribution to $d$ averaged over all orders of adding the choices[41,42]; the values sum to $d$ under joint perturbation. A Shapley value can be negative when one choice offsets another: that of the entrant set was negative in seven configurations (all within 0.003 of zero) and that of the aggregation rule in two (−0.011 and −0.004); they are shown as zero in Fig. 5a.

Design and protocol were first compared without attribution, as $d(S)$ for the design choices of a leaderboard (U and, where recorded, K) and for its protocol choices (those of N, M, A and E that it allows), with the Monte Carlo standard error of their difference taken over the paired rebuilds, and likewise for the resampling of the experiments (U; K in the four Open Problems tasks) against A and E together (Supplementary Table 12). The share attributed to the experimental design is the sum of the Shapley values of U and K divided by $d$ under joint perturbation. It is conditional on the choices a leaderboard allows, so the Shapley values were also computed from the same $d(S)$ on restricted sets of choices: those that every leaderboard allows (the resampling of the experiments, A and E), all choices but M, all but K and all but N (Supplementary Table 11). Shares by benchmark are means over the configurations of a benchmark. Two conventions were varied with 1,000 rebuilds: the published metric or rule as one of the possible draws, so that a rebuild keeps the published rule one time in three, and the items of the four Open Problems tasks drawn within datasets as units of the design. The others were varied in turn with 300 rebuilds: entrants kept with probability 0.5 or 0.9; two rules (mean score and mean rank) or four (adding a $z$-score floored at zero); one kind left out at random instead of kinds drawn with replacement; and five or twenty leading models (Supplementary Note 17 and Supplementary Table 10).

## Reversed pairs and the leader of a rebuild

For each of the 45 pairs among the ten reference leaders of a configuration we computed the share of rebuilds, with both models among the entrants, in which the order of the pair was the reverse of the reference order, for the design choices alone, the protocol choices alone and all choices. A pair counts as resolved when its gap is at least its resolution (below); 348 of the 720 pairs were. For each rebuild we recorded whether its leader belonged to the 95% confidence set for the best model of the published leaderboard, given that a member of the set was among the entrants. The resolution and the design choices use resamples of the same units, so their agreement is partly by construction; the protocol choices do not enter the resolution. As a check that uses no experiment twice, the units of each configuration with at least 18 units (13 configurations) were divided at random into halves 500 times. On one half we took the ten leaders, the gap and the resolution of each pair (Student $t$ quantile times the standard error from the unit-level differences) and the confidence set (300 resamples); on the other half we recorded which pairs were reversed and whether its leader belonged to that set. For zero-shot ProteinGym the analysis was repeated with the leaderboard’s official aggregation as the reference order and as the aggregation rule, with proteins resampled within function types and the metric replaced by each of the four other published metrics (Supplementary Note 19).

## Report card

Supplementary Table 9 summarizes each leaderboard. For each choice, the component is the stability $S = 1 - 2d$ of the top-ten order when that choice is perturbed alone, with $d$ as defined above; joint stability is $1 - 2d$ under joint perturbation of all the choices a leaderboard allows, and also over the choices available for every leaderboard; and leader retention is the share of joint rebuilds with the reference leader present in which it stayed first. Without ties and for a fixed set of models, $S$ is Kendall’s $\tau$ between the rebuilt and the reference order of the ten leaders, averaged over rebuilds; it is negative when more than half of the pairs change. Joint stability under the alternative conventions for rules, entrants and kinds correlated with the reference values at $\rho \geq 0.97$, and that for five and twenty leading models at $\rho = 0.66$ and 0.90 (Supplementary Table 10).

## Value of added experiments

For ProteinGym’s zero-shot leaderboard under the official rule (assays averaged within protein and function type, then proteins within function type, then the five types), the components $\sigma^2_{\mathrm{U}}$ and $\sigma^2_{\mathrm{T}}$ were fitted within each function type for the ten leaders. The error variance of a contrast between two models is

$$2 \sum_{k} \frac{1}{5^2 U_k^2} \sum_{u} \left[ \sigma^2_{\mathrm{U},k} + \frac{\sigma^2_{\mathrm{T},k} + v_k}{n_u} \right], \tag{6}$$

with $U_k$ proteins in type $k$ and $n_u$ assays of protein $u$. The value of one further protein with one assay is the reduction of this sum; allocations of $N$ proteins were found by adding one at a time where the reduction was largest, which is optimal for this separable convex objective[45]. The model’s standard error was 13% above the root-mean-square bootstrap standard error of the 45 leading-pair differences (proteins resampled within function types). As a model-free check, six random proteins of one type were deleted (30 repetitions per type) and the change of that bootstrap standard error was compared with the prediction. The values of one further protein of two types are compared as the ratio of these marginal reductions (48 for binding against stability). The minimum-variance allocation was compared with rules that use no variance components: each new protein given to the type with the fewest proteins so far, equal numbers for the five types, the present proportions, and a single type (Supplementary

Table 13). The projections assume that new proteins of a type have the variance components of the present ones and that every assay costs the same.

## Data

All data are public; sources, versions and retrieval dates are listed in Supplementary Table 1. All raw files match downloads made in December 2026, byte for byte or, for the TDC files, by value (439 entries).

- **ProteinGym**[1]. Substitution benchmark. Zero-shot: 96 models with at least 95% assay coverage by 217 DMS assays (Spearman). Supervised: 11 models by 217 assays. Model types come from the official summary table, and model first-appearance dates from 18 historical repository versions.
- **CASP14 and CASP15**[3,4]. GDT_TS of first models on evaluation domains (93 and 112 domains). Server groups were identified by the suffix of their group number in the official result files.
- **CASP16**[35] **and CASP17**[36]. CASP16: first-model GDT_TS on 154 evaluation units from the domain score table, belonging to 58 targets once versions of a target at successive prediction stages are merged. CASP17: first-model whole-target GDT_TS from the monomer table of the final results (posted on 29 November 2026), for the 24 of 48 targets with scores, 23 of which passed the coverage filter. For both rounds, groups with at least 90% of units and units with at least 80% of groups were kept, and remaining missing cells were filled with task means.
- **Open Problems**[5]. Official scaled scores (0, negative control; 1, positive control) for the six tasks with at least eight methods and six dataset-by-metric items. Thirty-four control methods were excluded; as in the Open Problems overall score, failed runs were scored 0 and scores limited to 0–1, and two items on which every method then scored 0 were dropped (alternatives: Supplementary Note 9).
- **Nucleotide Transformer benchmark**[6]. Matthews correlation coefficient (MCC) over fine-tuning runs (ten runs in 266 of 270 cells and 9–14 in the other four): 15 models by 18 tasks. DNABERT-1, which covers three tasks, was excluded.
- **HEST**[7]. Pearson correlation: 26 models by 9 tasks.
- **TDC ADMET**[8]. Twenty-two leaderboard pages; mean and standard deviation over five seeds; 40 models.

## Score transformations

All matrices were oriented so that higher is better. Spearman and Pearson correlations were Fisher-$z$ transformed; GDT_TS was divided by 100; Open Problems scaled scores and MCC were used as they are; and TDC scores were $z$-standardized within each task, with the sign flipped for error metrics.

## Variance components

For an $m \times t$ matrix we used ANOVA estimators of a two-way random-effects model:

$$\sigma_m^2 = \frac{\mathrm{MS}_m - \mathrm{MS}_{\mathrm{res}}}{t}, \qquad \sigma_t^2 = \frac{\mathrm{MS}_t - \mathrm{MS}_{\mathrm{res}}}{m}, \qquad \sigma_{mt}^2 = \mathrm{MS}_{\mathrm{res}} - \sigma_{\mathrm{e}}^2 \tag{7}$$

for the model, task and interaction variance, where $\mathrm{MS}_m$, $\mathrm{MS}_t$ and $\mathrm{MS}_{\mathrm{res}}$ are the mean squares of models, tasks and residuals, $\sigma^2_{\mathrm{res}} = \mathrm{MS}_{\mathrm{res}}$ and $\sigma^2_{\mathrm{e}}$ is the measurement-noise variance of a cell value. Shares are of $\sigma^2_m + \sigma^2_{mt} + \sigma^2_{\mathrm{e}}$. The noise variance was set as follows.

- **ProteinGym:** the mean over assays of $1.06/(n_j - 3)$, the approximate variance of a Fisher-$z$ Spearman correlation on $n_j$ single mutants[46,47]. This is variant-sampling noise under independent variants; counting all scored variants instead of single mutants would halve it. Experimental noise was bounded separately with 24 near-replicate assay pairs, ProteinGym assays with the same UniProt identifier and phenotype class (Supplementary Note 1).

- **Nucleotide Transformer and TDC:** the mean within-cell variance over training runs (seeds), divided by the number of runs for reported values and undivided for a single run.
- **Other benchmarks:** no estimate; interaction includes noise.

Bootstrap intervals for variance shares used 1,000 resamples of tasks and are indicative for matrices with fewer than ten tasks. The latent structure of the ProteinGym interaction and its prediction from assay annotations are described in Supplementary Methods 2.

### Reliability of the top-ten order

For the ten models with the highest mean score, let $V$ be the variance (divisor 10) of their ten observed means and $E$ the average, over the ten, of the variance of each model’s contrast (its mean minus the mean of the ten) when the benchmark’s units are resampled with replacement. With $U$ units,

$$G = 1 - \frac{U}{U - 1} \frac{E}{V}, \tag{8}$$

set to 0 when negative; $E$ was computed by linearization and checked by Monte Carlo resampling. With tasks as the unit, $G$ equals the two-way ANOVA estimate $\sigma^2_m/(\sigma^2_m + \sigma^2_{\text{res}}/t)$ computed on the ten models (largest difference $5 \times 10^{-5}$ over the complete matrices), and the number of units for $G = 0.9$ is $U \times 9(1 - G)/G$. Because the ten are selected on the same data, $G$ is a conditional, range-restricted reliability.

The unit was the protein (UniProt entry) for ProteinGym, the structure target for CASP and the task elsewhere (dataset-by-metric items for Open Problems). As sensitivity analyses we used single assays or domains as the unit, counted the 64 assays of the Tsuboyama study as one unit (123 units), and resampled Open Problems datasets (three to six per task for the four non-spatial tasks). Intervals are percentile intervals from 2,000 resamples of the same unit, with the ten re-selected in each resample, so that the estimate and its interval refer to the same unit and include selection uncertainty; models were held fixed because $G$ is conditional on the entrants. A split-half check (Spearman–Brown, 1,000 splits) was within 0.1 of $G$ for each of the 14 configurations tested (all except CASP16 and CASP17; Extended Data Fig. 1). Nested designs and ProteinGym’s official aggregate are described in Supplementary Methods 2. $G$ is a ratio of variances and not the probability that an order is correct. Units are resampled without regard to the kind of task, so that $G$ also reflects how the mix of kinds varies between resamples; resampling within kinds as fixed strata is reported for ProteinGym in Supplementary Note 13.7.

### Resolution and the number of units needed

For each pair among the ten leading models, the standard error $s$ of the difference between their mean scores was estimated as its standard deviation over 100,000 resamples of the benchmark’s $U$ units, multiplied by $\sqrt{(U/(U - 1))}$ because the bootstrap variance of a mean is $(U - 1)/U$ times the unbiased estimate. The resolution of the pair was $t \cdot s$, with $t$ the 0.975 quantile of Student’s $t$ distribution with $U - 1$ degrees of freedom (2.57 for 6 units, 2.31 for 9, 1.97 for 186): the difference that a two-sided test at the 5% level would just declare non-zero for that pair, ignoring selection and multiplicity. A gap was counted as resolved when the observed difference was at least the resolution of its pair. Adjacent pairs are selected on the same data, so these comparisons are descriptive and not selection-valid tests[48]; counts are given uncorrected and with a Holm correction over the nine adjacent pairs of each leaderboard. With the uncorrected rule of 1.96 bootstrap standard deviations, 27 instead of 22 gaps were resolved, the difference arising in the two leaderboards of six and seven units.

Because $s$ scales as $U^{-1/2}$, a gap $d$ would equal 1.96 standard errors with $U(1.96s/d)^2$ units, at which a true gap of that size would be declared resolved about half the time (about twice as many units give 80% power); Fig. 2a applies this to the median gap and the median standard error of the nine adjacent pairs of each configuration. It takes the observed gaps at face value; gaps between neighbors in an observed order are inflated by noise, so the figure tends to understate the requirement, and for a single leaderboard it is uncertain several-fold. For ProteinGym’s official score, proteins were resampled within function types (200 protein-by-type units). In CASP16, domains of one target, including its versions at successive prediction stages, were resampled together (58 targets).

CASP ranks groups by sums of $z$-scores, of GDT_TS or of an assessors’ formula that combines several measures[35,49,50]; mean GDT_TS was analyzed because it is defined identically in the four rounds. As a sensitivity analysis, each round was re-scored in both official ways with the same groups, units and resampling. As in the official scores, the $z$-score of each measure was floored before weighting; the accuracy self-estimate (ASE) of the formulas is the QSE column of the result tables[35]. The tables carry every term for CASP14 and CASP16, and terms with 77% and 94% of the weight, which were renormalized, for CASP15 and CASP17. On the official domain sets, our sums correlated with the published ones at $r \geq 0.997$ in CASP14, CASP15 and CASP16 (Supplementary Note 15.5). With datasets instead of items as the units of four Open Problems tasks, whose items are metrics computed on three to six datasets, 23 instead of 22 of the 144 adjacent gaps were resolved, with changes in both directions between tasks; three to six units make these values imprecise, so items remain the primary unit. Without the four tasks, 17 of 108 adjacent gaps were resolved and 8 of 12 configurations had more than one model in the confidence set (Supplementary Note 9).

## Alternative metrics

The resolution, the confidence set for the best model and $G$ were recomputed, with the same units and rules, for each benchmark’s other published metrics: AUC, MCC, normalized discounted cumulative gain and top-10% recall of the ProteinGym zero-shot assays and mean squared error of the supervised assays (sign flipped), from the official assay-level files; GDT_HA, LDDT and TM-score of first models in CASP14–17; and F1 score and accuracy of the Nucleotide Transformer benchmark. These were analyzed on their reported scales; each leaderboard used the same resamples for every metric.

## Design study

For each adjacent pair among the ten leading models, the task-level differences between the two models were split by moments into a component shared by the tasks of a resampling unit ($\sigma^2_u$), one between tasks of a unit ($\sigma^2_w$) and known measurement noise ($\sigma^2_{\mathrm{e}}$: for ProteinGym $2 \times 1.06/(n_j - 3)$, an upper bound that ignores the correlation of two models’ errors on the same variants; for the Nucleotide Transformer benchmark and TDC, the sum of the two models’ run variances of the mean). With $T$ tasks in units of sizes $n_k$, the variance of the mean difference is

$$\sigma_u^2 \frac{\sum_k n_k^2}{T^2} + \frac{\sigma_w^2 + \sigma_{\mathrm{e}}^2}{T}. \tag{9}$$

Removing noise, multiplying the tasks per unit or multiplying the units changes these terms as in a decision study[22,23]; the projected resolution, with the $t$ quantile for the new number of units, is given relative to the present one as the median over the nine pairs. The present standard error from these components was within 6% of the bootstrap value in every configuration. Projections were checked against random quarters and halves of the units, one task per unit and 2 or 5 of the 10 Nucleotide Transformer runs (40 subsamples, 2,000 resamples each). Within-unit projections are reported only where the one-task-per-unit check agreed within 10% (not CASP15); with the Tsuboyama study as one unit, one cluster of 64 assays made the moment estimates unreliable and that variant is not used (Supplementary Note 16).

## Candidate best models, leader stability and rank intervals

From 2,000 resamples of the same units we recorded, for the ten leading models, the share of the 45 pairs whose observed order was kept in at least 95% of resamples, the mean width of the 95% rank intervals, the share of resamples in which the observed leader stays first, and the leading group, the models first in at least 5% of resamples (a descriptive set without guaranteed coverage). A 95% confidence set for the best model was formed from the models not rejected by a one-sided bootstrap max-$t$ test of being at least as good as every other model[37]. For ProteinGym (27 model families assigned by name; for example, all ESM-2 sizes, or all ProSST[51] vocabularies with VenusREM) and the Nucleotide Transformer benchmark (five families), the same quantities were also computed with each family represented by its best member.

Under ProteinGym’s official hierarchical aggregation (assay, UniProt entry, function type; reproduced with $r = 0.99999$), proteins were resampled within function types; sub-leaderboards and single tasks are described in Supplementary Methods 2.

Rank intervals for ProteinGym’s official score used 4,000 resamples of proteins within function types, recording each model’s difference from the leader, its rank among all 96 models and pairwise order frequencies. Intervals are 2.5th and 97.5th percentiles, with rank limits rounded outwards, and the standard deviation of each model’s difference from the leader was compared with the standard-error column of the official summary file. For the Nucleotide Transformer benchmark, ranks by mean MCC were recomputed with runs resampled within cells (tasks as given) and with tasks and runs resampled (tasks as a sample). Changes of leader on ProteinGym were replayed on the current release, with each model entering on the date of the repository version in which it first appeared. Single-task leaderboards and ProteinGym’s sub-leaderboards are shown in Extended Data Fig. 3, and the gain of the best ProteinGym model by assay stratum in Extended Data Fig. 6 (Supplementary Notes 4 and 11).

## Tasks as given and tasks as a sample

$G$ as defined above treats tasks as a sample: its error variance $\sigma^2_{\text{res}}/t$ contains interaction and noise. With tasks taken as given, interaction is part of what is measured and only noise is error, so the reliability of the order of the ten leading models is

$$1 - \frac{\sigma^2_{\text{e}}/t}{\sigma^2_m + \sigma^2_{\text{res}}/t}, \tag{10}$$

one minus the share of the variance of their observed means that is due to noise. We computed both where $\sigma^2_{\text{e}}$ could be estimated. As a check that does not rely on the variance model, we redrew measurement noise for every cell with tasks fixed (4,000 normal draws with the cell noise variance above) and, separately, resampled each benchmark’s units (2,000 resamples), and recorded how often two of the ten leading models kept their observed order and how often the leader stayed first.

## Held-out kinds of task and later assays

Nine configurations record kinds of task: ProteinGym’s five function types (zero-shot and supervised), four classes of genomic element in the Nucleotide Transformer benchmark, the five property classes of TDC ADMET and the datasets of four Open Problems tasks (Supplementary Note 15). Each kind was held out in turn, 43 in all. Kendall’s $\tau$ over all models was computed between the mean score on the remaining tasks and on the held-out kind. On the remaining tasks, 95% rank intervals among all models (2,000 resamples of the benchmark’s unit) were also computed for the ten models leading on those tasks, and we counted the models whose rank on the held-out kind lay inside. The reference for both statistics was 10,000 random held-out sets per kind, formed by drawing units in random order until the number of held-out tasks reached that of the kind, and analyzed in the same way (1,000 resamples). $P$ is one plus the number of random sets with a statistic at or below the observed one, divided by 10,001, and was adjusted over the 43 kinds by the method of Benjamini and Hochberg[52]. In the four configurations without a kind below its reference, most kinds hold two to six tasks, which gives the test little power. ProteinGym’s stability assays are essentially one study, so kind and source coincide there, and an Open Problems dataset contributes several correlated metrics. Intervals from resampling whole kinds instead of units did not restore coverage (Supplementary Note 15).

ProteinGym’s reference file records the version in which each assay entered the benchmark: 85 assays in version 0.1 (71 proteins; 1 stability assay) and 132 added in version 1.0 (120 proteins; 65 stability assays). The official aggregation was applied to each set. For the ten models leading on the earlier assays, 95% rank intervals among all 96 models were computed by resampling proteins among the earlier assays, and we counted the models whose rank on the later assays lay inside. A confidence interval for a rank is not a prediction interval for a rank on another finite set of assays, so the reference came from 500 random splits of proteins into sets of the same sizes, which also served as the reference for Kendall’s $\tau$ over all 96 models. In a second run with 2,000 random splits, the ten models leading on the earlier assays were kept fixed and the pairs among them whose order was reversed on the later assays were counted, also without the stability assays, without the later assays of the five proteins that occur in both sets, and with one model per family, the member of each of the 27 families that scored best on the earlier assays; $P$ is one plus the number of random splits with a count at least as large, divided by 2,001 (Supplementary Note 14).

## Entrant and aggregation rules

The CASP-style $z$-score sum computes, for each task, $z$-scores over all entrants (population standard deviation), removes entrants with $z < -2$ and recomputes the mean and standard deviation, sets negative $z$ to 0, scores missing tasks as 0 and ranks entrants by the sum over tasks[49,50]. The complete-case rule keeps entrants with 100% coverage. The imputation rule keeps entrants with at least 90% coverage and imputes task means; the CASP variance shares (Fig. 1c) and reliability estimates (Fig. 2b) use this matrix, and restricted maximum likelihood without imputation gave top-ten $G$ within 0.01 of it (Supplementary Note 7.8).

TDC controls used the 21 tasks shared by all 17 models (P-glycoprotein inhibition dropped), with leader stability recomputed for the 14 complete models and for the 14 plus each 21-task model in turn; $z$-scores fixed on a reference set gave the same result (Supplementary Note 12).

## Missing entries

For incomplete matrices we fitted

$$y_{ij} = \mu + a_i + b_j + e_{ij} \tag{11}$$

by restricted maximum likelihood (REML)[29], computing $V^{-1}$ through the Woodbury identity. On complete matrices this reproduces the ANOVA estimates (relative difference $< 10^{-6}$ on ProteinGym). When 10–30% of the cells of the ProteinGym top-10 matrix were masked, at random or preferentially for weaker models (20 repetitions each), REML estimates of top-ten $G$ stayed within 0.014 of the complete-data value, whereas mean imputation lowered them by up to 0.081 (Supplementary Note 3).

## Simulations

Synthetic matrices were drawn with model, model-by-cluster and model-by-task components set to the estimates for six cases (96 models by 217 tasks in 186 or 123 clusters; 14 by 22; 13 by 7; and two leaderboards of low reliability, 15 by 18 and 23 by 33), with 500–1,000 replicates each. We recorded the coverage of nominal 95% intervals for $G$ and, with 1,000 resamples per replicate, the coverage of rank intervals and of the confidence set for the best model, the share of wrongly ordered pairs among pairs declared ordered and the sign of leads declared resolved (Supplementary Notes 13 and 15). On the leaderboards of 7 and 18 units, leads declared resolved had the wrong sign in 7 of 12 cases; rank intervals and the confidence set are preferred there, and $G$ is indicative. Effects were drawn from normal distributions without near-duplicate entrants, so these simulations are more favorable than some of the leaderboards.

## Task subsets

The selection of ten-assay subsets and their evaluation (Supplementary Figs. 1–6) are described in Supplementary Methods 1.

## Statistics and reproducibility

The hypothesis tests are the one-sided bootstrap max-$t$ test that forms the confidence set for the best model ($\alpha = 0.05$); the comparison of each gap with the resolution of its pair (two-sided, $\alpha = 0.05$, Student $t$ with $U - 1$ degrees of freedom for $U$ units), reported uncorrected and with a Holm correction over the nine adjacent pairs of a leaderboard; and the comparison of each held-out kind of task with its 10,000 random sets (one-sided; adjusted over the 43 kinds by the method of Benjamini and Hochberg[52], with Holm’s method in Supplementary Note 15.2). All other results are estimates with intervals. Unless stated otherwise, intervals are 95% percentile bootstrap intervals, and the resampling unit and number of resamples are given with each analysis above. No data were excluded other than by the coverage and control-method rules stated above. The scripts and result files regenerate every figure and table; an independent re-run of the resolution, CASP, held-out-kind and coverage scripts reproduced every saved value, and a later run with another version of the numerical library changed one held-out count by one model (Supplementary Note 15.2). The likelihood-ratio test of a variance component is one-sided (50:50 mixture of $\chi^2_0$ and $\chi^2_1$). The rank multiverse, the Shapley values, the frequencies with which pairs and leaders change, and the report card are descriptive: they summarize rebuilds of a leaderboard over stated alternatives and are not tests.

## Scope of inference

Treating tasks as a sample is a model, because benchmark tasks are chosen deliberately. The 16 configurations are not independent (six are Open Problems tasks, four are CASP rounds and two are TDC under different entrant rules), so counts over them describe this collection. The resampling unit is recorded only for ProteinGym and CASP. Projections of added data assume that new tasks resemble the present ones. The TDC aggregate is ours. The variance-component model assumes normal, homoscedastic effects; its reliabilities agreed with the resampling estimates where both apply, and its projections were checked against deletion of units. Components for kinds rest on three to six kinds, which the model treats as exchangeable; the reliability for other kinds among the ten leaders is adjusted for their selection under this model (Supplementary Note 18). The alternatives of the rank multiverse (three aggregation rules, the published metrics, deletion of a fifth of the entrants) are conventions; its shares are conditional on them and on the choices that a leaderboard allows, and both sensitivities are reported in Supplementary Note 17.

## Software

benchmetry (version 0.8.0; Python ≥3.9; NumPy, pandas and SciPy) implements these estimators (Extended Data Table 4); its functions take a `groups` argument so that related tasks are resampled together, and a command-line interface reports the main quantities for any models × tasks matrix. Its tests check synthetic matrices with known structure and reproduce the paper’s ProteinGym and Nucleotide Transformer results. Figures are generated from saved result files through per-figure data files, so that every displayed number can be traced to its source.

## Data availability

All data analyzed are public: ProteinGym (https://github.com/OATML-Markslab/ProteinGym and https://proteingym.org), CASP14–17 results (https://predictioncenter.org/download_area/), Open Problems (https://openproblems.bio; results files from https://github.com/openproblems-bio/website), the Nucleotide Transformer benchmark (https://huggingface.co/spaces/InstaDeepAI/nucleotide_transformer_benchmark), HEST (https://github.com/mahmoodlab/HEST) and the TDC ADMET leaderboards (https://tdcommons.ai/benchmark/admet_group/). Versions and retrieval dates are listed in Supplementary Table 1. The assembled score matrices, result files and per-figure source data had not been publicly deposited at the time of this preprint.

## Code availability

benchmetry and the analysis and plotting scripts had not been publicly released at the time of this preprint.

## Additional information

Extended Data are included at the end of this document. The Supplementary Information cited in the text is not included in this preprint. Correspondence and requests for materials should be addressed to Guo-Yue Lv.

# Tables

**Table 1 | Choices behind a leaderboard rank, the flaw that follows from each, how it is measured and what remedies it.** Two choices belong to the experimental design and four to the scoring protocol; they are the six that are perturbed in Fig. 5. Evidence is for the 16 configurations analyzed; $G$, reliability of the order of the ten leading models.

| Source | Choice behind a rank | Flaw | Diagnostic | Evidence | Remedy |
| --- | --- | --- | --- | --- | --- |
| Experimental design | Units sampled (proteins, targets, datasets); related tasks share a unit | Margins below the sampling error are read as ranks; related tasks are counted as independent evidence | Resolution of each pair; confidence set for the best model; design effect | 22 of 144 gaps between adjacent leaders resolved; no single best model in 12 of 16 configurations; resolved pairs reversed in 4% of rebuilds and unresolved pairs in 32%. ProteinGym with assays weighted equally: 217 assays, about 40 effective; CASP16: 154 evaluation units, 72 effective | Report the resolution and the set of candidate best models; record unit and study of each task and resample units, not tasks; add independent units |
| Experimental design | Kinds of task | A rank reflects the benchmark’s mix of kinds | Ranking on a held-out kind against random held-out sets; $G$ for other kinds of task | ProteinGym: Kendall’s $\tau$ 0.57 between the rankings on held-out stability or organismal-fitness assays and on the remaining assays, against 0.88 for random sets; $G$ 0.92 for other proteins and 0.56 (0.22–0.81) for other kinds | Report by kind; add under-represented kinds |
| Scoring protocol | Measurement noise | Error bars from training runs describe the smallest uncertainty | Share of noise; $G$ for the tasks as given | Noise 1–5% of score variance; interaction 13–45 times larger; $G$ at least 0.98 for the tasks as given | State which reading of a rank an interval refers to; further runs narrow it little |
| Scoring protocol | Metric | The leader changes with the metric | Order under the other published metrics | Leader changed under 7 of 19 alternative metrics; another published metric changes the order of 2–28% of leading pairs | State the primary metric in advance; report the order under the others |
| Scoring protocol | Aggregation rule | The leader changes with the rule | Order under three common rules | Another rule changes the order of 1–36% of leading pairs; the leader changed between our reconstructions of CASP’s two official rules in CASP15 and CASP17 | State the rule; report the sensitivity to it |
| Scoring protocol | Entrant set and missing entries | First place and, with relative scores, the order of two models depend on who is ranked | Order under deletion of entrants; coverage rules | TDC: leader first in 99.8% of resamples, 55% after one model is admitted; 2–3% of leading pairs change order when a fifth of the entrants is deleted | Aggregate absolute scores or standardize against a fixed reference set; state the coverage rule |

# Figures

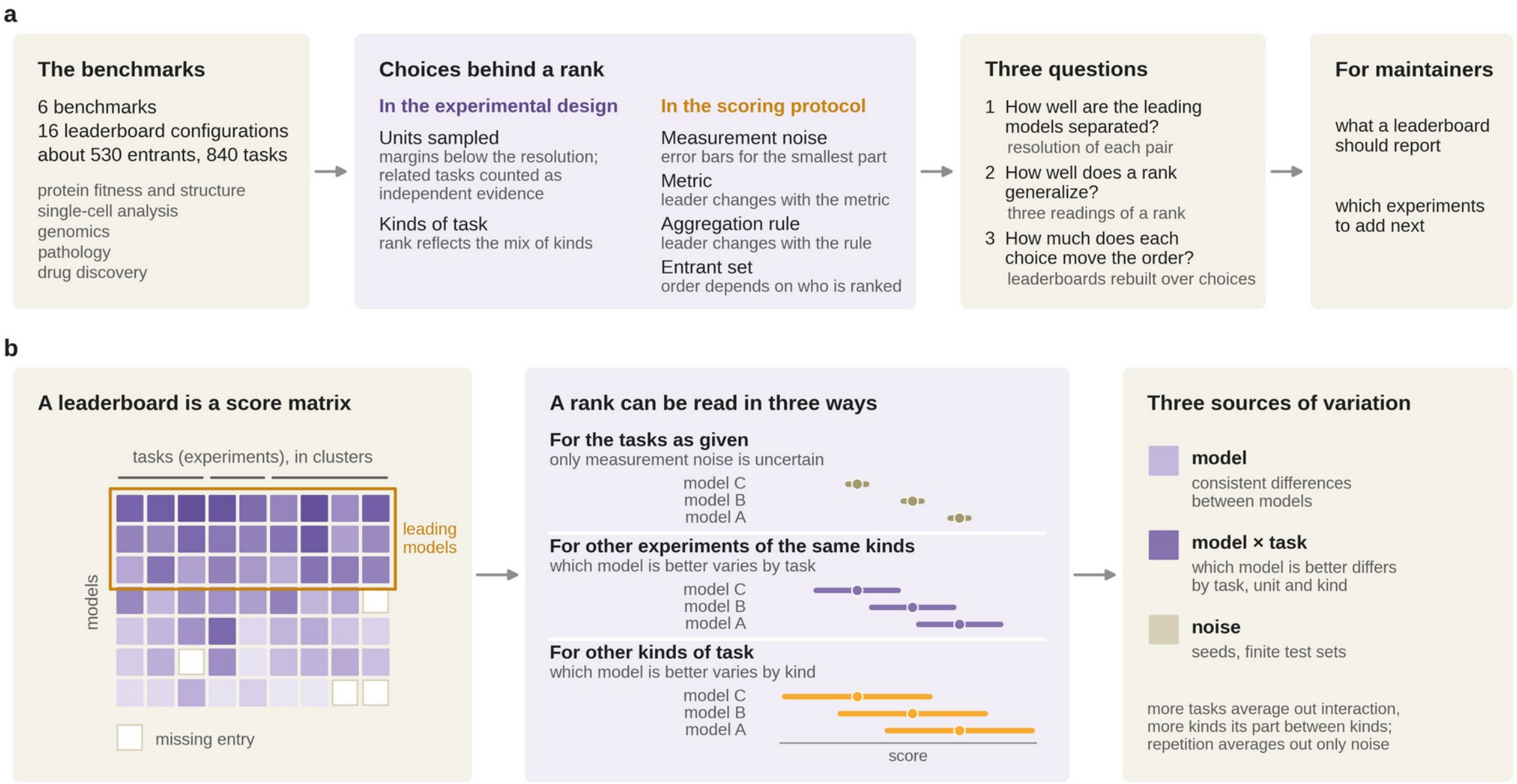

**c**

| | | | | | Share of score variance | | |
| --- | --- | --- | --- | --- | --- | --- | --- |
| **Benchmark matrix** | **Modality** | **Models** | **Tasks** | **Score analyzed** | model | **interaction** | noise |
| ProteinGym zero-shot | protein fitness | 96 | 217 | Spearman | 36% | **60%** | 5% |
| ProteinGym supervised | protein fitness | 11 | 217 | Spearman (cross-validated) | 63% | **37%** | |
| CASP14 | protein structure | 97 | 93 | GDT_TS, first models | 58% | **42%** | |
| CASP15 | protein structure | 79 | 112 | GDT_TS, first models | 41% | **59%** | |
| CASP16 | protein structure | 40 | 154 | GDT_TS, first models | 18% | **82%** | |
| CASP17 | protein structure | 57 | 23 | GDT_TS, first models | 11% | **89%** | |
| Open Problems: batch integration | single cell | 19 | 74 | scaled metric scores | 45% | **55%** | |
| Open Problems: dimensionality reduction | single cell | 23 | 33 | scaled metric scores | 8% | **92%** | |
| Open Problems: label projection | single cell | 16 | 24 | scaled metric scores | 68% | **32%** | |
| Open Problems: denoising | single cell | 11 | 6 | scaled metric scores | 56% | **44%** | |
| Open Problems: spatial decomposition | single cell | 13 | 7 | scaled metric scores | 85% | **15%** | |
| Open Problems: spatially variable genes | single cell | 14 | 50 | scaled metric scores | 69% | **31%** | |
| Nucleotide Transformer benchmark | DNA | 15 | 18 | MCC, 10 runs | 51% | **48%** | 1% |
| HEST | pathology | 26 | 9 | Pearson | 55% | **45%** | |
| TDC ADMET, complete entrants | small molecule | 14 | 22 | task metrics, 5 seeds | 39% | **57%** | 4% |
| TDC ADMET, 21 common tasks | small molecule | 17 | 21 | task metrics, 5 seeds | 44% | **53%** | 3% |

model   model × task interaction   noise, where estimable   not estimable   circle area: share 10% 50% 100%

**Fig. 1 | Overview of the benchmarks, the choices behind a rank and the questions asked. a,** The benchmarks analyzed; the choices on which a rank depends and which a reader of a leaderboard does not see, two in the experimental design and four in the scoring protocol (gray, the flaw that follows from each); the three questions of this study; and what the answers are used for. **b,** A leaderboard is a matrix of scores for models on tasks. Tasks are experiments, some of them related (bars above the matrix), and some entries are missing. A rank can be read for the tasks as given, when only measurement noise is uncertain; for other experiments of the kinds included, when the variation between tasks in which model is better adds uncertainty; or for other kinds of task, when the variation between kinds is added. The matrix and intervals are schematic. **c,** The 15 score matrices analyzed (16 configurations; TDC ADMET under two rules for incomplete entrants): numbers of models and tasks (bars scaled to the largest value in each column), the score analyzed and the shares of score variance other than the task effect that are due to models, to model-by-task interaction and to measurement noise (circles, area proportional to the share). Noise could be estimated for ProteinGym zero-shot, the Nucleotide Transformer benchmark and TDC ADMET; elsewhere (hatched) interaction includes noise. CASP17, the 23 whole targets scored so far.

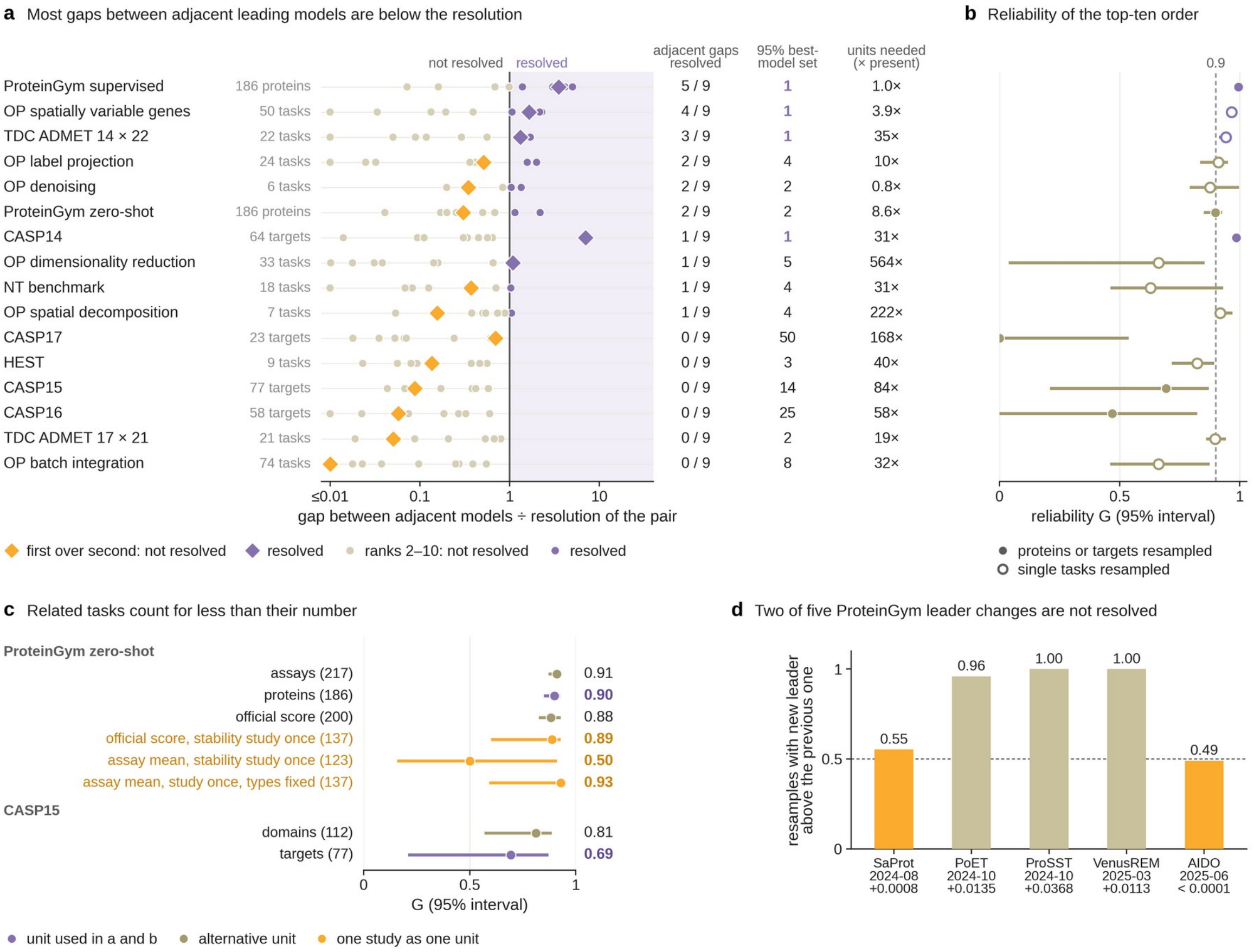

**Fig. 2 | Most gaps between leading models are below the resolution. a,** The nine gaps between adjacent models among the ten leaders of each configuration, each divided by the resolution of its pair (diamonds, first over second; circles, ranks 2–10; values below 0.01 are drawn at 0.01). Gray labels, the resampling unit and its number. Right, the number of adjacent gaps resolved, the size of the 95% confidence set for the best model (purple, a single model) and the number of units at which the median adjacent gap would equal 1.96 standard errors, as a multiple of the number present; a benchmark of that size would resolve such a gap about half of the time. **b,** Reliability $G$ of the order of the ten leading models (circles) with 95% bootstrap intervals (lines; 2,000 resamples of the unit in **a**, drawn without regard to the kind of task), rows as in **a**. Filled circles, related tasks resampled together (proteins or structure targets); open circles, tasks resampled singly; purple, configurations whose confidence set is a single model. **c,** $G$ and its 95% interval under different resampling units for ProteinGym zero-shot and CASP15 (numbers of units in parentheses); orange, the 64 assays of one stability study counted as one unit: under the official score, under equal assay weights with units resampled without regard to function type, and under equal assay weights with the five function types as fixed strata (Supplementary Note 13.7). **d,** Share of resamples of proteins in which each new ProteinGym leader outranks its predecessor under the official aggregation, with the date of the change and the margin in mean Spearman correlation, recomputed on the current release. For the last pair, a separate resampling run gave 52% (Extended Data Fig. 5b). Dashed lines, 0.9 (**b**) and 50% (**d**). OP, Open Problems; NT, Nucleotide Transformer.

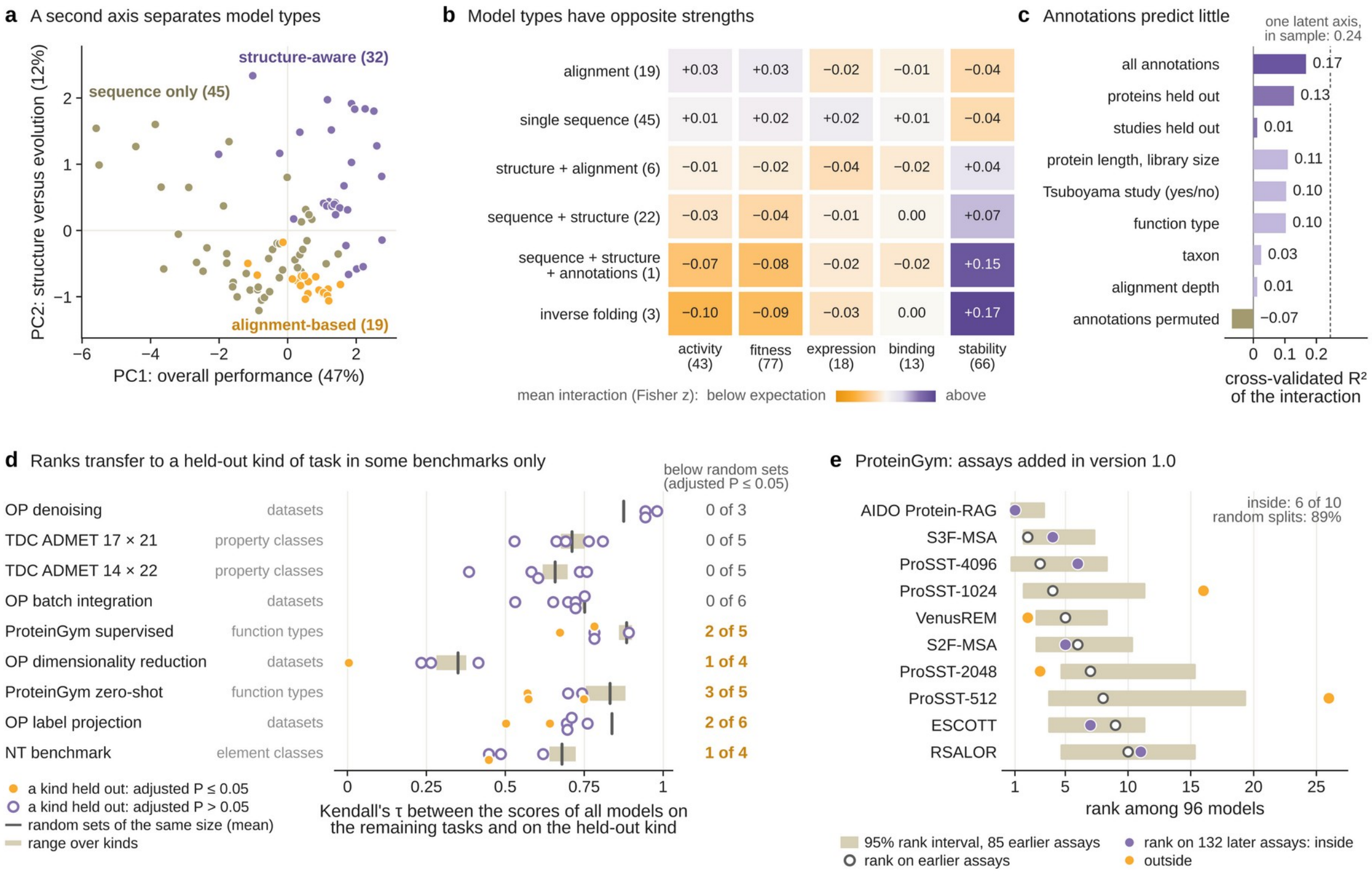

**Fig. 3 | Rankings depend on the kinds of task that a benchmark contains. a,** ProteinGym zero-shot models ($n = 96$) on the first two principal components of the assay-centered score matrix, by model class. **b,** Mean interaction (Fisher-$z$ units) of each model type with each assay function type; positive values mean that the type scores above what its overall level and the difficulty of the assays predict. Numbers of models and assays in parentheses; fitness, organismal fitness. **c,** Share of the interaction variance predicted from assay annotations (cross-validated $R^2$): all annotations with single assays, whole proteins or whole studies held out; one group of annotations at a time, with assays held out; and annotations permuted across assays. Dashed line, share captured in sample by the best single latent axis. **d,** Each recorded kind of task held out in turn (circles): Kendall’s $\tau$ over all models between the mean score on the remaining tasks and on the held-out kind. Vertical lines, mean of $\tau$ over random held-out sets of the same size (10,000 per kind); shaded bars, range of that mean over the kinds of a benchmark; filled orange circles, kinds with $\tau$ below that of the random sets ($P \leq 0.05$ after Benjamini–Hochberg adjustment over the 43 kinds), counted on the right. **e,** The ten models leading on the 85 ProteinGym assays of version 0.1: 95% rank interval from those assays (bar), rank on those assays (open circle) and rank on the 132 assays added in version 1.0 (filled circle; orange, outside the interval). Ranks are among all 96 models. Random splits, mean share inside for 500 random splits of proteins into sets of the same sizes. The four models outside their intervals belong to one model family (ProSST and VenusREM), as does one model of each of the 13 pairs among the ten whose order differs between the two sets of assays. OP, Open Problems; NT, Nucleotide Transformer.

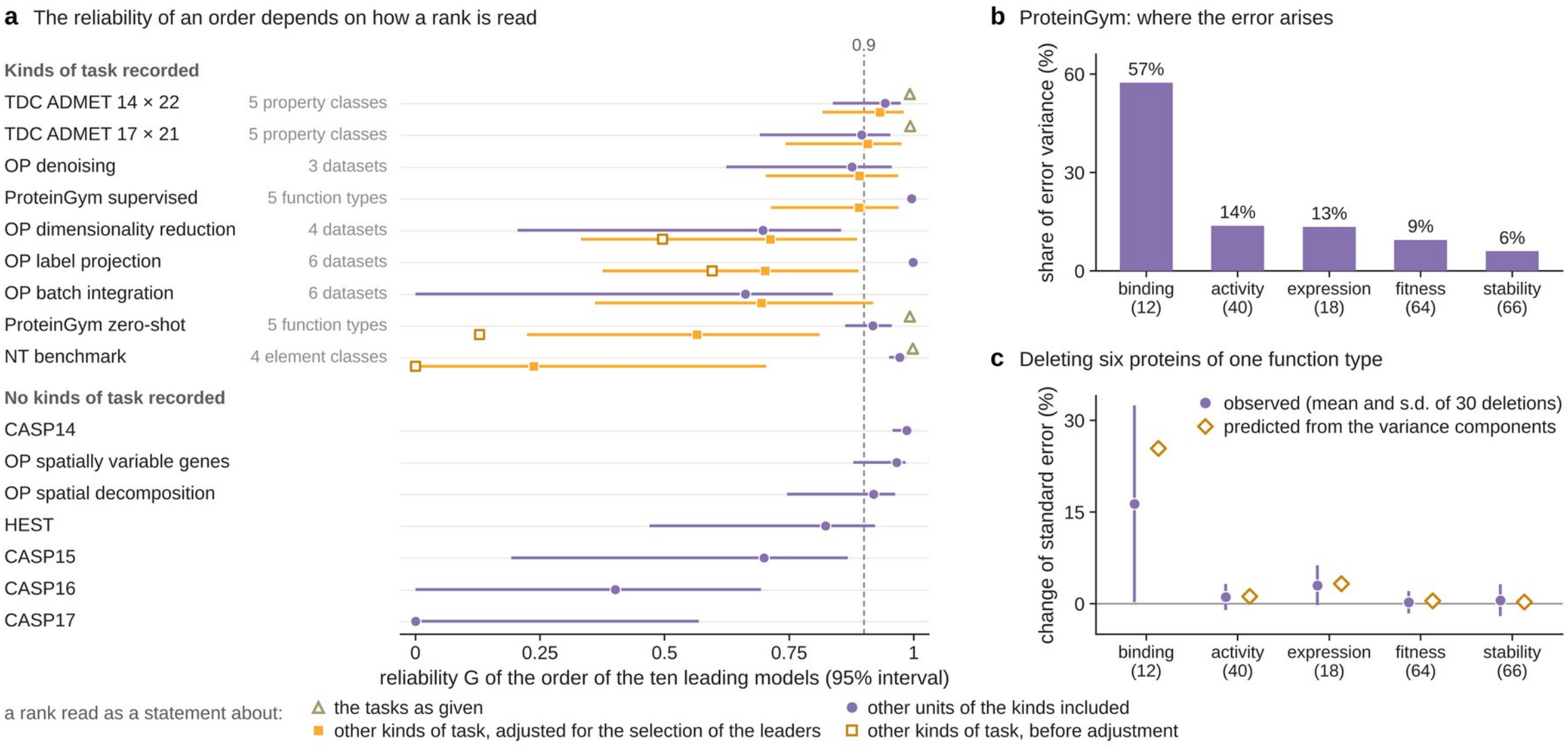

**Fig. 4 | Three readings of a rank, and the value of added experiments. a,** Reliability $G$ of the order of the ten leading models when a rank is read as a statement about the tasks as given (triangles; the four configurations in which measurement noise could be estimated), about other units of the kinds of task included (circles) and about other kinds of task (squares; the nine configurations that record kinds), from the variance-component model. Lines, 95% intervals: parametric bootstrap (300 simulated leaderboards) for other units; for other kinds, the estimate and its interval are adjusted by simulation for the selection of the ten leaders on the same scores (filled squares; Methods), and open squares give the estimate before adjustment where the two differ by more than 0.05. Gray labels, the kinds recorded and their number. Dashed line, 0.9. **b,** ProteinGym zero-shot models under the official aggregation: share of the error variance of a comparison between two leading models that arises in each function type. Numbers in parentheses, proteins of that type; fitness, organismal fitness. **c,** Change in the root-mean-square bootstrap standard error of the 45 differences between the ten leading models after six proteins of one function type are deleted (circles, mean of 30 random deletions; lines, s.d.) and the change predicted from the variance components in **b** (diamonds). OP, Open Problems; NT, Nucleotide Transformer.

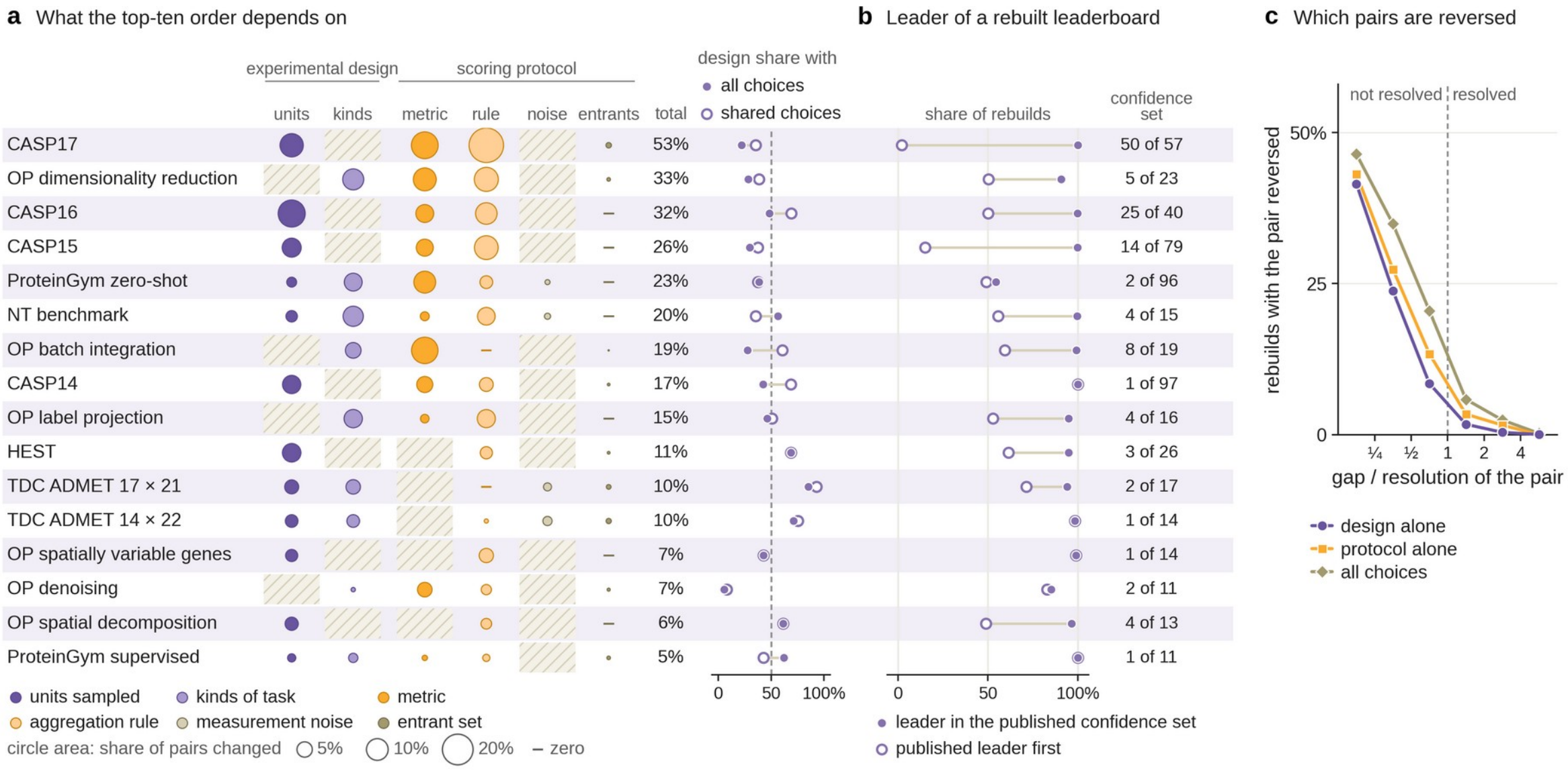

**Fig. 5 | What a rebuilt leaderboard changes and what it keeps. a,** Share of the 45 pairs among the ten leading models whose order differs from the reference order when a leaderboard is rebuilt with all the choices it allows perturbed jointly (total; mean of 1,000 rebuilds), and the part attributed to each choice by Shapley values (circles, area proportional to the share). A perturbed choice always differs from the published one. Purple, choices of the experimental design (units sampled; kinds of task); other colors, choices of the scoring protocol (metric; aggregation rule; measurement noise; entrant set). In four Open Problems tasks (batch integration, denoising, dimensionality reduction and label projection) every item is a metric computed on a dataset: the datasets are resampled as kinds and the set of metrics as the metric. Hatched cells, the benchmark records nothing with which the choice can be assessed. Dashes, negative Shapley values, shown as zero (entrant set in seven configurations, all within 0.003 of zero; aggregation rule in two, −0.011 and −0.004). Right, share of these changes that is attributed to the experimental design when all the choices that a leaderboard allows are perturbed (filled circles) and when only the choices that every leaderboard allows are (resampling of the experiments, rule and entrants; open circles). Dashed line, 50%. **b,** Leader of a leaderboard rebuilt with all its choices perturbed jointly, rows as in **a**. Open circles, share of rebuilds in which the published leader, where still among the entrants, stays first; filled circles, share of rebuilds whose leader belongs to the 95% confidence set for the best model of the published leaderboard, where a member of the set is among the entrants. Right, the size of that set and the number of models. **c,** Share of rebuilds in which a pair among the ten leaders stands in the reverse of the reference order, against the ratio of the pair’s gap to its resolution: means over the 720 pairs of the 16 configurations in six groups of 116, 84, 172, 204, 90 and 54 pairs (ticks, the boundaries between groups), when the design choices are perturbed alone, the protocol choices alone and all choices jointly. Dashed line, a ratio of 1, from which a pair counts as resolved. OP, Open Problems; NT, Nucleotide Transformer.

# Extended Data

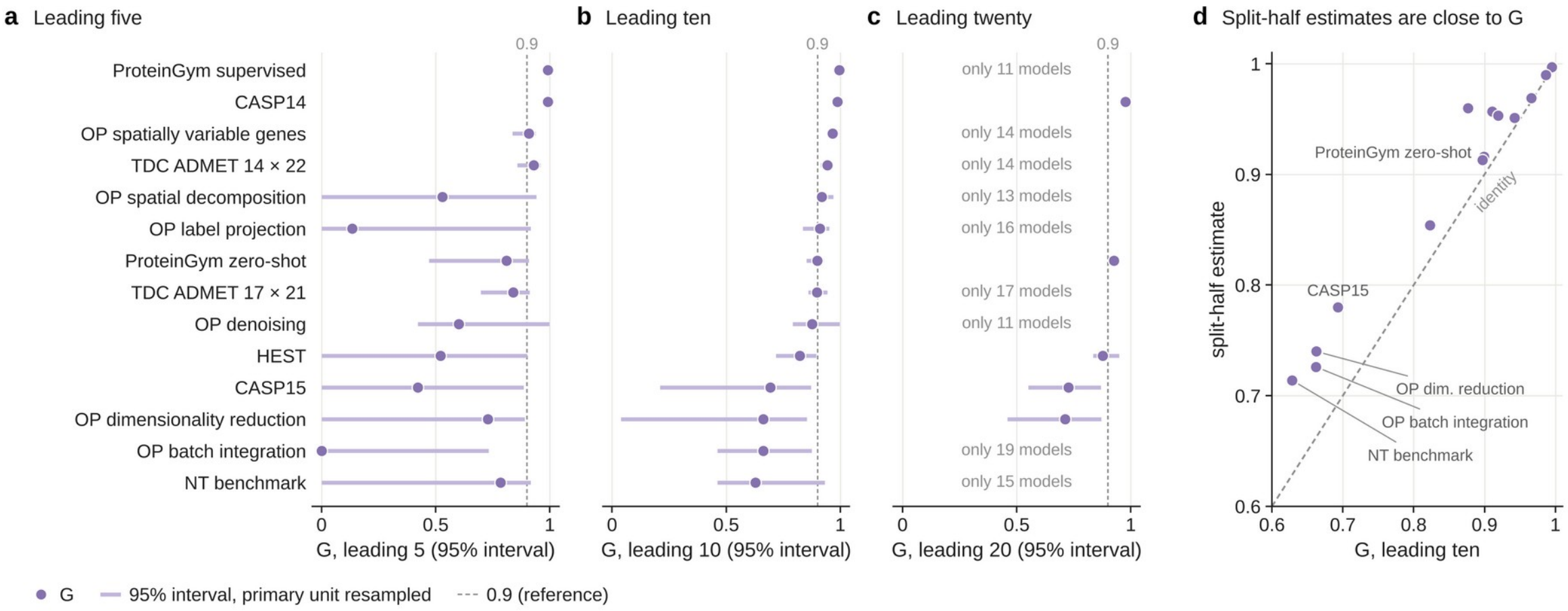

**Extended Data Fig. 1 | Reliability by size of the leading set, and a split-half check. a–c,** Reliability $G$ of the order of the leading 5 (**a**), 10 (**b**) and 20 (**c**) entrants with 95% bootstrap intervals, as in Fig. 2b, for 14 configurations (all except CASP16 and CASP17); the leading 20 are given only for leaderboards with more than 20 models. Dashed line, 0.9. **d,** Split-half estimate (Spearman–Brown) against $G$ for the same 14 configurations, each in its own resampling unit; the two were within 0.1 of each other. Dashed line, identity. OP, Open Problems; NT, Nucleotide Transformer.

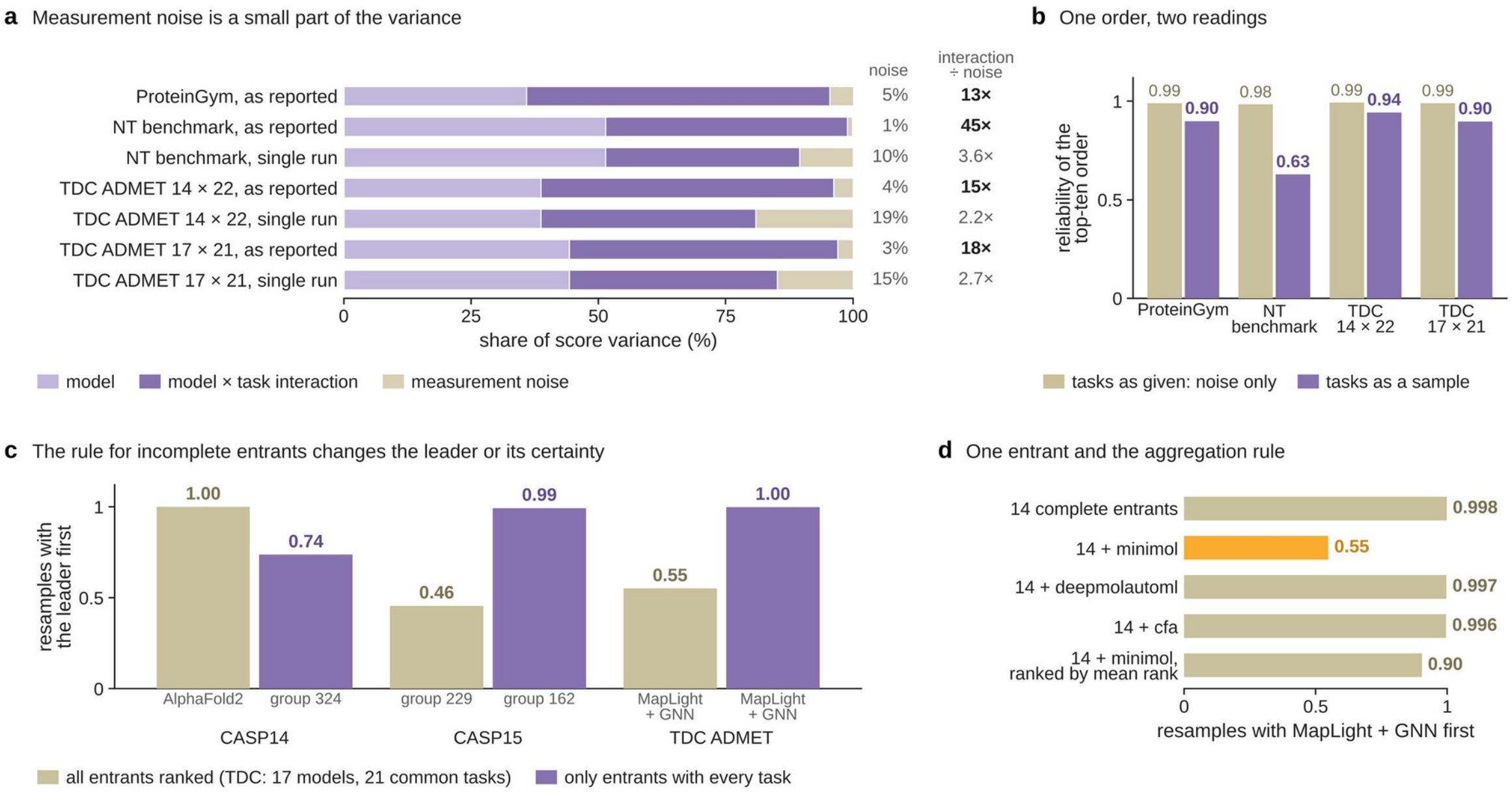

**Extended Data Fig. 2 | Measurement noise and the entrant set.** **a,** Shares of score variance for scores as reported and for a single run, in the configurations in which measurement noise could be estimated (training-run variance for the Nucleotide Transformer (NT) benchmark and TDC ADMET; sampling variance over variants for ProteinGym, which has no training runs). Right, share of noise and ratio of interaction to noise. **b,** Reliability of the order of the ten leading models with tasks taken as given (only measurement noise varies) and with tasks treated as a sample (units resampled as in Fig. 2b, where intervals are given). **c,** Leader, and share of resamples in which it stays first, when entrants with missing tasks are kept (CASP: $z$-score sum over all groups, with missing targets scored as zero; TDC: the 17 models with at least 21 tasks, on the 21 common tasks) and when only entrants with every task are ranked. In CASP14, all 33 complete groups are servers, because four domains came from server-only targets. **d,** TDC ADMET on the same 21 tasks: share of resamples in which MapLight + GNN stays first among the 14 complete entrants and among the 14 plus each 21-task model in turn; for minimol, also under ranking by mean rank.

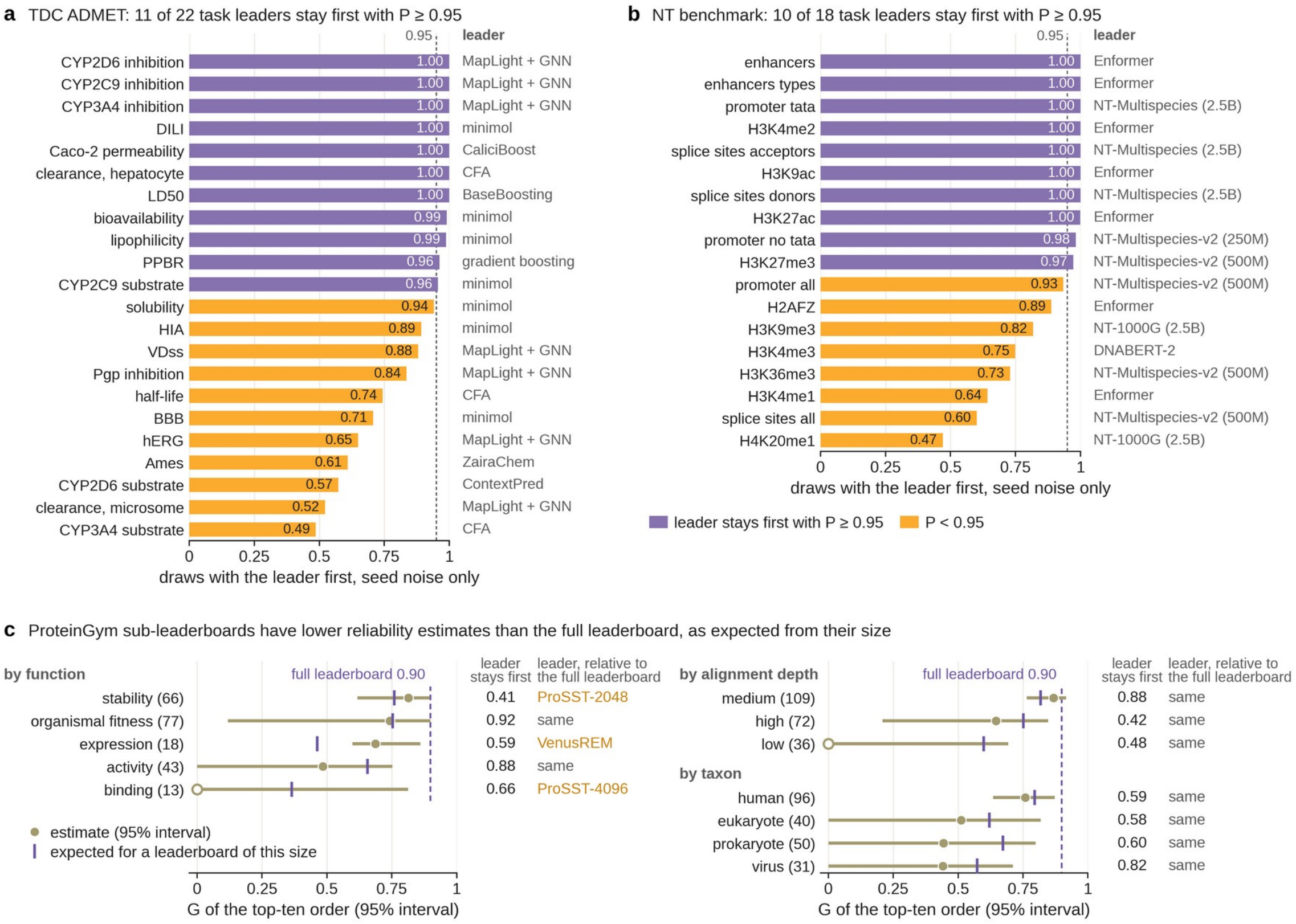

**Extended Data Fig. 3 | Single-task leaderboards and ProteinGym sub-leaderboards. a,b,** Share of draws in which the leader of each task (named on the right) stays first when training seeds are redrawn (TDC ADMET, 22 tasks, five seeds; **a**) or resampled (Nucleotide Transformer (NT) benchmark, 18 tasks, ten runs; **b**). Dashed line, 0.95. **c,** The 12 ProteinGym sub-leaderboards (number of assays in parentheses): $G$ of the ten leading models of each (circles; lines, 95% intervals, proteins resampled), share of resamples in which its leader stays first, and whether its leader is that of the overall leaderboard. Dashed line, $G$ of the full leaderboard; ticks, $G$ expected for a leaderboard with the same number of proteins and the variances of the full one; open circles, estimates truncated at 0. The 64 stability assays of one study are counted as separate proteins here.

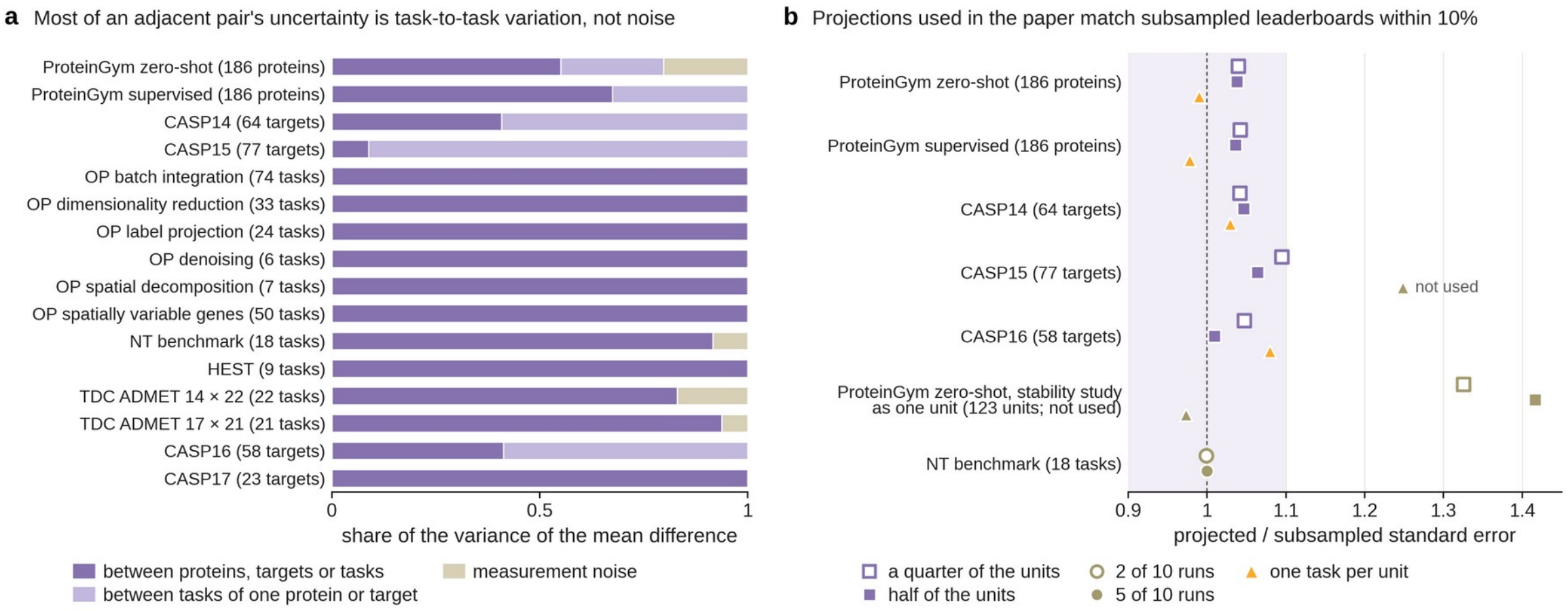

**Extended Data Fig. 4 | What limits the resolution of adjacent pairs, and checks of the projections. a,** Shares of the variance of the mean difference between adjacent leading models (mean over the nine adjacent pairs among the ten leaders of each configuration): variation between resampling units (proteins, structure targets or tasks), variation between tasks of one protein or target beyond measurement noise, and measurement noise where it could be estimated (for ProteinGym, an upper bound). Where each unit is one task, all task-to-task variation is between units. Numbers of units in parentheses. **b,** Projected standard error of the mean difference divided by the standard error observed on subsampled leaderboards (median over the nine adjacent pairs; 40 subsamples): random quarters and halves of the units with all their tasks, one random task per unit, and 2 or 5 of the 10 fine-tuning runs of the Nucleotide Transformer (NT) benchmark. Shaded band, 0.9–1.1. Projections that were not used are labeled (Supplementary Note 16). OP, Open Problems.

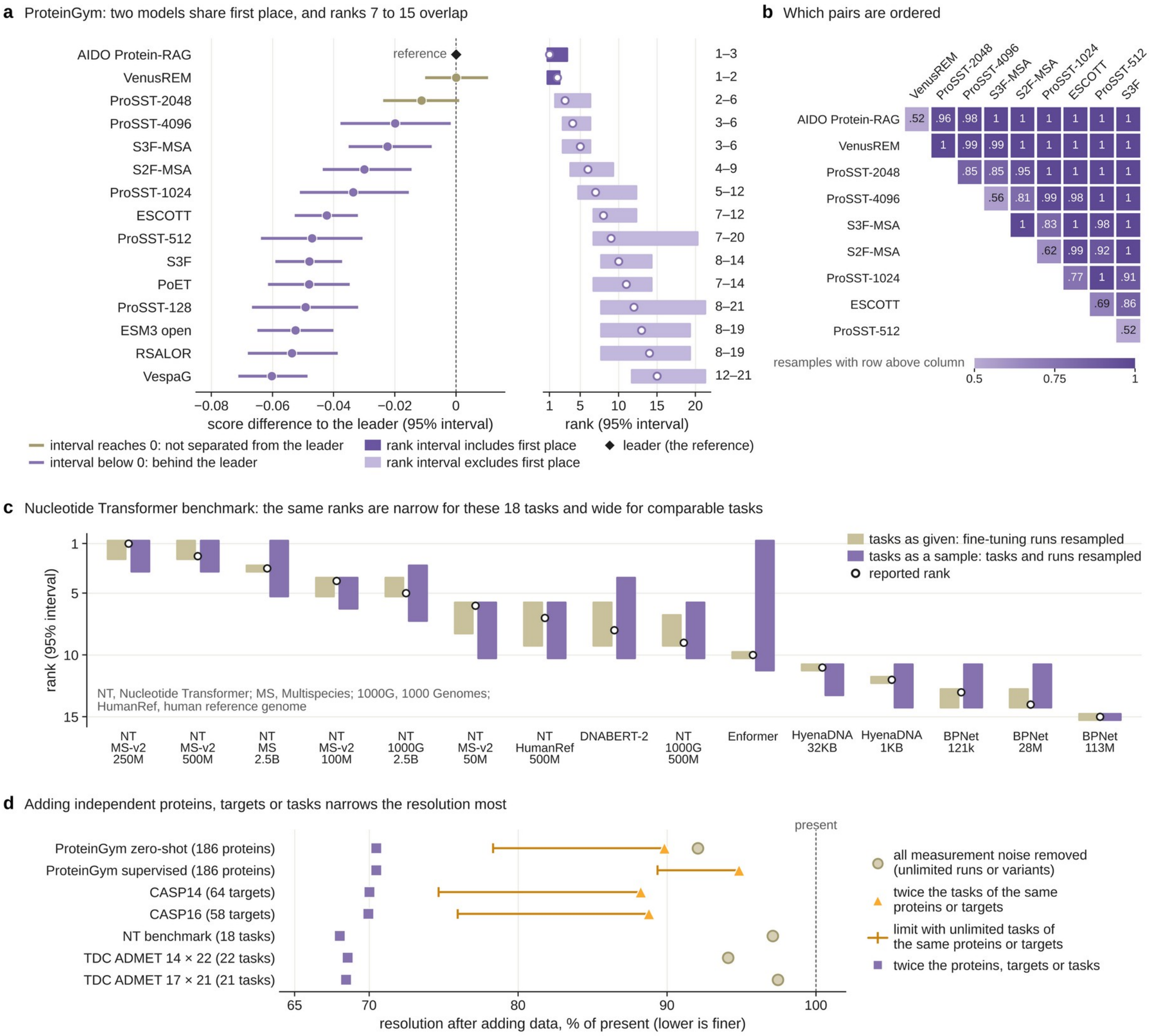

**Extended Data Fig. 5 | A leaderboard reported with its resolution, and what would narrow it. a,** The 15 leading ProteinGym models under the official aggregation: difference from the leader and rank, each with a 95% interval (4,000 resamples of proteins within function types; intervals are computed for each model separately, not simultaneously). **b,** Share of resamples in which the row model outranks the column model, for the ten leading models. **c,** Nucleotide Transformer (NT) benchmark: 95% rank intervals with the 18 tasks taken as given (fine-tuning runs resampled) and with tasks treated as a sample (tasks and runs resampled). Circles, reported rank. **d,** Resolution of adjacent leading models after adding data, as a percentage of the present resolution (median over the nine adjacent pairs among the ten leaders): with all measurement noise removed (for ProteinGym, an upper bound), with twice as many tasks of the proteins or targets already included (triangles; lines reach the limit with unlimited such tasks) and with twice as many proteins, targets or tasks. Shown are the configurations in which noise could be estimated or related tasks are recorded.

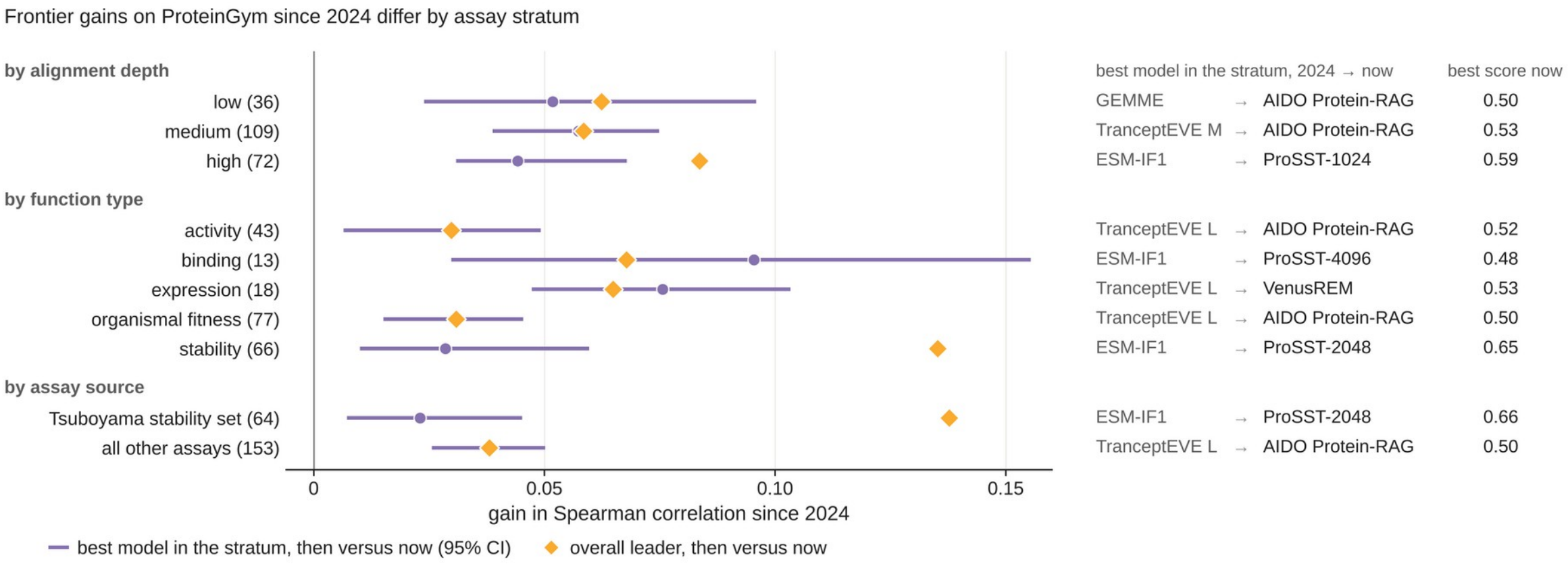

**Extended Data Fig. 6 | Where ProteinGym progress happened.** Gain in Spearman correlation of the best model in each assay stratum from before to after 1 January 2024 (circles; lines, 95% assay-bootstrap intervals) and gain of the overall leader on the same stratum (diamonds). Numbers of assays in parentheses. Right, the best model of each stratum before and after that date, and its present score.

**Extended Data Table 1 | Reported flaws of benchmarks that the published scores do not allow to be assessed.**

| Reported flaw | Why public scores do not suffice | What an assessment needs |
| --- | --- | --- |
| Leakage between training and test data, for example through sequence homology or shared datasets[31,32] | Scores do not record what each entrant was trained on | Training data of each entrant; similarity-controlled splits |
| Errors and artifacts in reference values | A leaderboard holds one reference per task | Replicate or orthogonal experiments (bounded for ProteinGym in Supplementary Note 1) |
| Weak or missing baselines[33,34] | Depends on which methods were entered | Simple baselines run under the benchmark’s protocol |
| Unequal tuning and compute effort[11] | Not recorded with the scores | Tuning budget of each entrant |
| Adaptation to a public test set through repeated use | Needs tasks that no entrant has seen | New or withheld tasks (for ProteinGym, the version split of Fig. 3e) |
| Relevance of a task to its application[53] | External to the benchmark | Prospective or experimental validation |

**Extended Data Table 2 | Resolution of each leaderboard.** For the ten leading models of each configuration: the lead of the first model over the second and the resolution of that pair; the median of the nine gaps between adjacent models and the median resolution of those nine pairs; the number of the nine gaps that are at least as large as the resolution of their pair; and the size of the 95% confidence set for the best model among all entrants. The resolution of a pair is the standard error of the difference between the two models’ mean scores, from 100,000 resamples of the units shown, multiplied by the Student $t$ quantile for that number of units (Methods). It is given on the scale analyzed and is specific to a pair: closely related models are resolved more finely than the medians shown. In four Open Problems tasks (batch integration, denoising, dimensionality reduction and label projection) every item is one metric on one of three to six datasets; with datasets as units, 0, 6, 0 and 0 of their adjacent gaps were resolved, against 0, 2, 1 and 2 with items (Supplementary Note 9). Fisher $z$, Fisher-transformed correlation; GDT_TS, on its scale of 0–100; $z$-score, mean over tasks of scores standardized within each task. *The zero-shot matrix under ProteinGym’s official aggregation; not one of the 16 configurations.

| Leaderboard | Scale | Units resampled | Lead | Resolution of the lead | Median adjacent gap | Median adjacent resolution | Adjacent gaps resolved (of 9) | Candidate best models |
|---|---|---|---|---|---|---|---|---|
| ProteinGym zero-shot | Fisher $z$ | 186 proteins | 0.0051 | 0.017 | 0.0062 | 0.018 | 2 | 2 of 96 |
| ProteinGym zero-shot, official score* | Spearman | 200 proteins within function types | 0.000044 | 0.010 | 0.0047 | 0.021 | 2 | 3 of 96 |
| ProteinGym supervised | Fisher $z$ | 186 proteins | 0.068 | 0.019 | 0.022 | 0.022 | 5 | 1 of 11 |
| CASP14 | GDT_TS | 64 targets | 21 | 3.0 | 0.41 | 2.3 | 1 | 1 of 97 |
| CASP15 | GDT_TS | 77 targets | 0.14 | 1.6 | 0.22 | 2.1 | 0 | 14 of 79 |
| CASP16 | GDT_TS | 58 targets | 0.014 | 0.25 | 0.096 | 0.75 | 0 | 25 of 40 |
| CASP17 | GDT_TS | 23 targets | 0.25 | 0.36 | 0.057 | 0.79 | 0 | 50 of 57 |
| Open Problems batch integration | scaled score | 74 items | 0.00026 | 0.052 | 0.0073 | 0.042 | 0 | 8 of 19 |
| Open Problems denoising | scaled score | 6 items | 0.00028 | 0.00082 | 0.013 | 0.016 | 2 | 2 of 11 |
| Open Problems dimensionality reduction | scaled score | 33 items | 0.050 | 0.046 | 0.0019 | 0.046 | 1 | 5 of 23 |
| Open Problems label projection | scaled score | 24 items | 0.012 | 0.024 | 0.0074 | 0.025 | 2 | 4 of 16 |
| Open Problems spatial decomposition | scaled score | 7 datasets | 0.00021 | 0.0014 | 0.0056 | 0.10 | 1 | 4 of 13 |
| Open Problems spatially variable genes | scaled score | 50 datasets | 0.10 | 0.061 | 0.030 | 0.061 | 4 | 1 of 14 |
| Nucleotide Transformer benchmark | MCC | 18 tasks | 0.0018 | 0.0048 | 0.0021 | 0.013 | 1 | 4 of 15 |
| HEST | Fisher $z$ | 9 tasks | 0.0028 | 0.021 | 0.0028 | 0.021 | 0 | 3 of 26 |
| TDC ADMET, 14 entrants | $z$-score | 22 tasks | 0.17 | 0.13 | 0.052 | 0.33 | 3 | 1 of 14 |
| TDC ADMET, 17 entrants | $z$-score | 21 tasks | 0.015 | 0.30 | 0.076 | 0.35 | 0 | 2 of 17 |

**Extended Data Table 3 | The results under each benchmark’s other published metrics.** For each leaderboard, the metric analyzed in the paper (primary) and the alternatives: the number of the nine gaps between adjacent leading models that exceed the resolution of their pair, the size of the 95% confidence set for the best model, the reliability $G$ of the order of the ten leading models, and the leading model (*, different from the leader under the primary metric). Same resampling units, resamples and rules as in the paper; the alternative metrics are analyzed on their reported scales. Across the 19 alternatives, 0–5 adjacent gaps were resolved and the leader changed in 7. In CASP17, 57 groups have GDT_TS and GDT_HA scores and 58 have LDDT and TM-score; among the 57 groups scored on all four metrics, each metric has the leader shown. NDCG, normalized discounted cumulative gain; MSE, mean squared error (sign flipped); MCC, Matthews correlation coefficient; GDT_HA, high-accuracy global distance test; LDDT, local distance difference test.

| Leaderboard | Metric | Models | Units | Adjacent gaps resolved (of 9) | Confidence set for the best | $G$ | Leader |
|---|---|---|---|---|---|---|---|
| ProteinGym zero-shot | Spearman (primary) | 96 | 186 proteins | 2 | 2 | 0.90 | AIDO Protein-RAG (16B) |
| | AUC | 96 | 186 proteins | 1 | 2 | 0.90 | AIDO Protein-RAG (16B) |
| | MCC | 96 | 186 proteins | 2 | 2 | 0.89 | AIDO Protein-RAG (16B) |
| | NDCG | 96 | 186 proteins | 2 | 4 | 0.88 | S3F-MSA* |
| | Top-10% recall | 96 | 186 proteins | 0 | 14 | 0.32 | S3F-MSA* |
| ProteinGym supervised | Spearman (primary) | 11 | 186 proteins | 5 | 1 | 0.99 | Kermut |
| | MSE | 11 | 186 proteins | 5 | 1 | 0.99 | Kermut |
| CASP14 | GDT_TS (primary) | 97 | 64 targets | 1 | 1 | 0.99 | group 427 |
| | GDT_HA | 97 | 64 targets | 2 | 1 | 0.99 | group 427 |
| | LDDT | 97 | 64 targets | 1 | 1 | 0.99 | group 427 |
| | TM-score | 97 | 64 targets | 1 | 1 | 0.98 | group 427 |
| CASP15 | GDT_TS (primary) | 79 | 77 targets | 0 | 14 | 0.69 | group 229 |
| | GDT_HA | 79 | 77 targets | 0 | 13 | 0.67 | group 229 |
| | LDDT | 79 | 77 targets | 0 | 30 | 0.18 | group 162* |
| | TM-score | 79 | 77 targets | 0 | 14 | 0.70 | group 162* |
| CASP16 | GDT_TS (primary) | 40 | 58 targets | 0 | 25 | 0.47 | group 022 |
| | GDT_HA | 40 | 58 targets | 0 | 20 | 0.31 | group 022 |
| | LDDT | 40 | 58 targets | 0 | 23 | 0.26 | group 022 |
| | TM-score | 40 | 58 targets | 0 | 29 | 0.50 | group 022 |
| CASP17 | GDT_TS (primary) | 57 | 23 targets | 0 | 50 | 0.00 | group 024 |
| | GDT_HA | 57 | 23 targets | 0 | 46 | 0.00 | group 603* |
| | LDDT | 58 | 23 targets | 0 | 45 | 0.00 | group 557* |
| | TM-score | 58 | 23 targets | 0 | 53 | 0.00 | group 634* |
| Nucleotide Transformer | MCC (primary) | 15 | 18 tasks | 1 | 4 | 0.63 | NT-Multispecies-v2 (250M) |
| | F1 | 15 | 18 tasks | 0 | 4 | 0.67 | NT-Multispecies-v2 (250M) |
| | Accuracy | 15 | 18 tasks | 0 | 4 | 0.62 | NT-Multispecies-v2 (250M) |

**Extended Data Table 4 | What a leaderboard can report, and the function that computes it.**

| Quantity | Why | Evidence | benchmetry |
|---|---|---|---|
| Rule for incomplete entrants and aggregation rule, with rankings under the alternatives | Either can decide the leader or its certainty | Extended Data Fig. 2c,d | `coverage_sensitivity` |
| The unit that was resampled, and which tasks are related | The nominal task count overstates the information in a benchmark | Fig. 2c | `groups` argument of the functions below; `nested_reliability` |
| Rank intervals with tasks as given (noise only), where per-run scores exist | States how certain ranks are for the tasks included | Extended Data Figs. 2b and 5c | — (resample runs within tasks; `decompose(noise_var=…)` gives the noise share) |
| Resolution: the smallest difference between two models distinguishable from zero | Lets a reader compare any margin with what the benchmark can resolve | Fig. 2a | `resolution` |
| Rank intervals with units resampled | States how certain ranks are for comparable tasks | Extended Data Fig. 5a,c | `rank_intervals` |
| Share of resamples in which each leading model outranks each other | Shows which neighbors are ordered | Extended Data Fig. 5b | `pairwise_order` |
| Candidates for first place: the 95% confidence set for the best model, or the models first in at least 5% of resamples | Replaces an unqualified first place by what the data support | Fig. 2a | `leading_group` |
| Ranks on each kind of task when it is held out, against random held-out sets | Shows whether ranks hold for kinds of task the benchmark lacks | Fig. 3d | `kind_transfer` |
| Reliability of the order of the leading models, with its interval | Summarizes the certainty of the order in one number for comparison across leaderboards | Fig. 2b | `design_reliability` |
| Where the uncertainty of adjacent pairs lies, and the resolution projected for added runs, related tasks or independent units | Shows which added data would narrow the resolution | Extended Data Fig. 5d | `design_study` |
| Scores per task and per run | Lets others recompute all of the above | Extended Data Fig. 2a | — |